\pdfoutput=1

\documentclass{article}

\usepackage{microtype}
\usepackage{graphicx}
\graphicspath{{figures/}}
\usepackage{subcaption}
\usepackage{booktabs}
\usepackage{multirow}
\usepackage{xcolor}
\usepackage{hyperref}

\usepackage[preprint]{icml2026}

\usepackage{amsmath}
\usepackage{amssymb}
\usepackage{mathtools}
\usepackage{amsthm}
\usepackage{bm}
\usepackage[capitalize,noabbrev]{cleveref}

\theoremstyle{plain}

\theoremstyle{definition}

\theoremstyle{remark}

\newcommand{\method}{\textsc{LoopBit}}
\definecolor{sigUp}{HTML}{2E7D4F}%
\definecolor{sigDn}{HTML}{B84A39}%
\let\origblacktriangle\blacktriangle
\let\origblacktriangledown\blacktriangledown
\renewcommand{\blacktriangle}{\text{\raisebox{0.12ex}{\textcolor{sigUp}{\scalebox{0.78}{$\origblacktriangle$}}}}}
\renewcommand{\blacktriangledown}{\text{\raisebox{0.12ex}{\textcolor{sigDn}{\scalebox{0.78}{$\origblacktriangledown$}}}}}

\newcommand{\tianchi}[1]{\textcolor{black}{#1}}%
\newcommand{\luo}[1]{{\color{black}#1}}%

\icmltitlerunning{\method{}: Quantize, Loop, Reinforce}

\begin{document}
\hypersetup{pdfauthor={Guanxiong Luo, Qianjun Zheng, Tianchi Yu, Junqing Ma}}

\twocolumn[
  \icmltitle{\method{}: Low-Bit Looped LLMs Whose Loops Learn to Refine}

  \icmlsetsymbol{equal}{*}

  \begin{icmlauthorlist}
    \setlength{\tabcolsep}{0pt}\begin{tabular*}{\textwidth}{@{\extracolsep{\fill}}cccc@{}}
      {\bf Guanxiong Luo}\textsuperscript{*}\,{\small(Weekends Lab)} &
      {\bf Qianjun Zheng}\textsuperscript{*}\,{\small(TUM)} &
      {\bf Tianchi Yu}\textsuperscript{*}\,{\small(UniPD)} &
      {\bf Junqing Ma}\textsuperscript{*}\,{\small(UTokyo)} \\
      {\fontsize{6.5}{7.5}\selectfont\ttfamily luoguan5@gmail.com} &
      {\fontsize{6.5}{7.5}\selectfont\ttfamily qianjun.zheng@tum.de} &
      {\fontsize{6.5}{7.5}\selectfont\ttfamily tianchi.yu@phd.unipd.it} &
      {\fontsize{6.5}{7.5}\selectfont\ttfamily majq.utokyo@gmail.com}
    \end{tabular*}
  \end{icmlauthorlist}

  \icmlkeywords{Model Compression, Ternary Quantization, Looped Transformers, Latent Reasoning, RLVR, Contrastive Decoding}

  \vskip 0.3in
]

\printNoticeOnly{\icmlEqualContribution (work done during weekends).}

\begin{abstract}
Below two bits per weight, distilled language models keep most of their knowledge but lose long-chain reasoning: a $1.30$\,GB ternary Qwen3.5-4B retains $86\%$ of the bf16 core score but only $29\%$ of its \textsc{AIME} score.
Looping layers adds computation without adding bits, yet strong looped models are pretrained as loops from scratch.
We present \method{}, which converts a dense checkpoint into a low-bit looped model by distillation, with no looped pretraining.
Every pass reuses one shared ternary core, and each refinement pass adds its own 16-bit low-rank correction, initialized from the quantization error the previous pass leaves, so the loop learns to refine rather than repeat.
Because all pass-specific parameters are 16-bit, reinforcement learning can then train the loop alone, leaving the ternary core, the one-pass model and the file size unchanged; we train it on rollouts decoded with LoopCD, which extrapolates the change a loop makes to the hidden state at no extra compute.
On Qwen3.5-4B, the $1.42$\,GB \method{} model ($5.9\times$ smaller than bf16) beats a $1.30$\,GB unlooped ternary model trained on the same data by $1.9$ points on the thinking-mode core average and $3.8$ on \textsc{AIME}.
Loop-only RL with LoopCD decoding then raises every benchmark average (core $+2.1$, \textsc{AIME 2025/26} $+6.5$, agentic \& reasoning $+7.0$, non-thinking core $+3.1$) with no significant loss on any benchmark, and widens the looped model's lead over its own single pass, which RL leaves unchanged, from $3.4$ to $4.8$ core and from $7.1$ to $11.5$ \textsc{AIME} points.
\end{abstract}

\section{Introduction}
\label{sec:intro}
\begin{figure*}[t]
  \vskip 0.04in
  \begin{center}
    \centerline{\includegraphics[width=\textwidth]{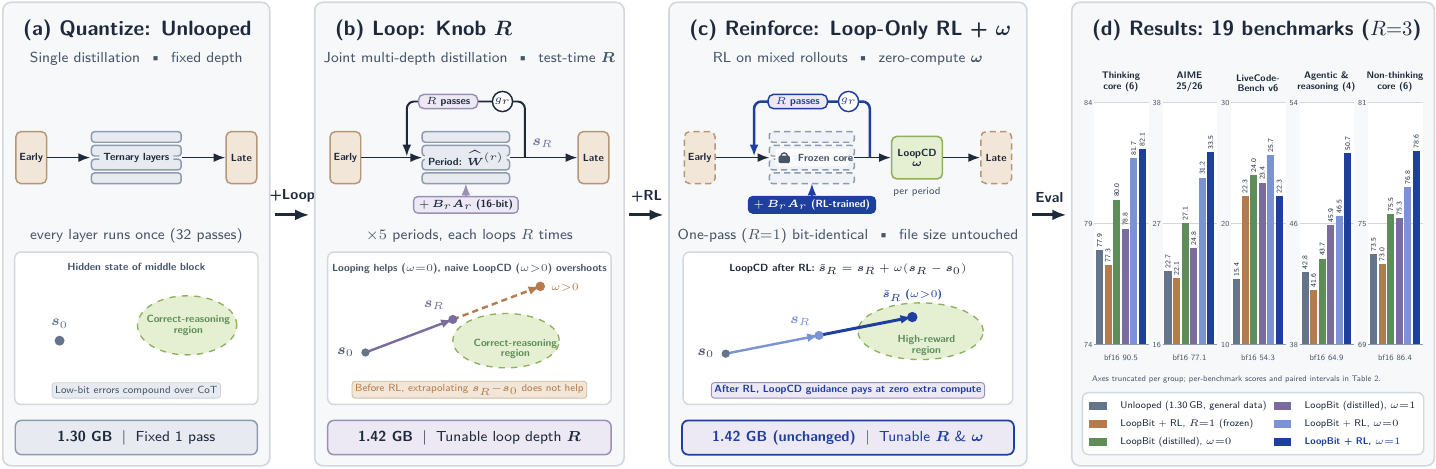}}
    \caption{\luo{Overview of \method{}. \textbf{(a) Quantize:} the unlooped ternary model ($1.30$\,GB) runs every layer once, and low-bit errors compound over long reasoning traces. \textbf{(b) Loop:} each of the five middle periods runs $R$ passes over one shared ternary core; pass $r$ adds its own 16-bit correction $\bm{B}_r\bm{A}_r$ to the previous pass's weight and is scaled by a token gate $g_r$. Unguided looping ($\omega{=}0$) helps, but LoopCD ($\omega{>}0$) does not help before RL. \textbf{(c) Reinforce:} loop-only RL freezes the core and trains only the 16-bit loop on mixed unguided and guided rollouts; LoopCD extrapolates each period's output, and after RL it improves the same weights at zero extra compute. \textbf{(d) Results} at $R{=}3$: the four benchmark averages and LiveCodeBench v6, which together cover all 19 benchmarks (each group has its own axis range; per-benchmark scores in \cref{tab:c3}). The unlooped model is distilled on the general data only and is not post-trained.}}
    \label{fig:rskip}
  \end{center}
  \vskip -0.22in
\end{figure*}

\tianchi{Long chains of thought have made 4B-scale dense models strong at math, code and tool use, but running them locally requires weights well below 4 bits on resource-constrained edge devices.
Below 2 bits per weight, quantization-aware distillation keeps much of a model's knowledge while long-chain reasoning breaks down: on Qwen3.5-4B ($8.41$\,GB in bf16), our $1.30$\,GB unlooped ternary model retains $86\%$ of the bf16 score on our six-benchmark core average ($77.9$ vs.\ $90.5$), yet drops from $77.1$ to $22.7$ on \textsc{AIME} (\cref{tab:c1}).
Per-token errors are small, but over tens of thousands of thinking tokens they compound \citep{alimaskina2026extreme,lian2026inflation}.}

\tianchi{When we cannot add bits, we can add computation per token.
Looped (latent-recurrent) transformers run a block of layers $R$ times to scale depth at a fixed parameter count \citep{dehghani2018universal,geiping2025recurrent,zhu2025virtual}.
Strong looped language models, however, are pretrained as loops from scratch \citep{fishman2026dory}, whereas open reasoning models are pretrained at fixed depth; existing work either quantizes models that are already looped \citep{zhao2026loopquant,li2026loopy} or upcycles dense checkpoints in full precision \citep{chen2026uploop,park2026loopus}.
Converting a dense checkpoint directly into a low-bit loop also hits a simple obstacle: if every pass reuses the same quantized weights, deeper passes compute the same function and, in our ablations, switch the designed gates off.}

\tianchi{
\method{} (\cref{fig:rskip}) converts a dense model into a looped ternary model via distillation: the early and late layers run once, while the middle block runs $R$ passes over one shared ternary core, and each pass adds its own 16-bit low-rank correction and token gate.
The corrections are initialized from the quantization error the previous pass leaves, so the passes form a partial-sum series toward the teacher's weight (architecture in \cref{fig:arch}).
\luo{With a modest parameter overhead for the loop, \method{} improves every benchmark average over the unlooped ternary baseline trained on the same data, even when compressed below the baseline's size.}}

\tianchi{\luo{Pure KL distillation only matches the teacher's next-token distribution and cannot recover all the reasoning capability lost to extreme quantization.}
To post-train for reasoning with reinforcement learning (RL), we use the fact that the ternary core is shared by all passes, while every pass-specific parameter in \method{} is 16-bit: RL freezes the ternary core and updates only the 16-bit loop parameters, leaving the one-pass ($R{=}1$) model bit-identical and the model size unchanged.
We pair loop-only RL with LoopCD \citep{liu2026loopcd}, which uses the loop's first pass as a weak reference to guide its final hidden state at zero extra compute.
\luo{On the distilled model, fixed-strength LoopCD guidance ($\omega{=}1$) overshoots close decisions and drifts across generated tokens \citep{liu2026loopcd} and lowers the thinking core (\cref{app:cdbefore}).
We train the 16-bit loop on mixed unguided ($\omega{=}0$) and guided ($\omega{>}0$) rollouts, each scored on-policy against the same group.
Because loop-only RL leaves the first pass untouched, the shift that LoopCD extrapolates then contains the RL update itself, and extrapolating that component alone reproduces LoopCD's gain (\cref{sec:c4}). The trained} weights improve every average unguided and gain further under LoopCD guidance, with no significant loss on any benchmark at $\omega{=}1$ (\cref{fig:rskip}d, \cref{tab:c3}).}

\tianchi{In summary, we contribute: 1) a joint quantize-and-loop conversion of a dense model via recursive per-pass 16-bit low-rank weights, token gates and multi-depth distillation; and 2) loop-only RL on mixed plain and LoopCD rollouts, which keeps the ternary core and model size fixed while making zero-compute extrapolation pay across benchmarks.}

\section{Looped Ternary Model}
\label{sec:method}

\begin{figure*}[t]
  \vskip 0.05in
  \begin{center}
    \centerline{\includegraphics[width=\textwidth]{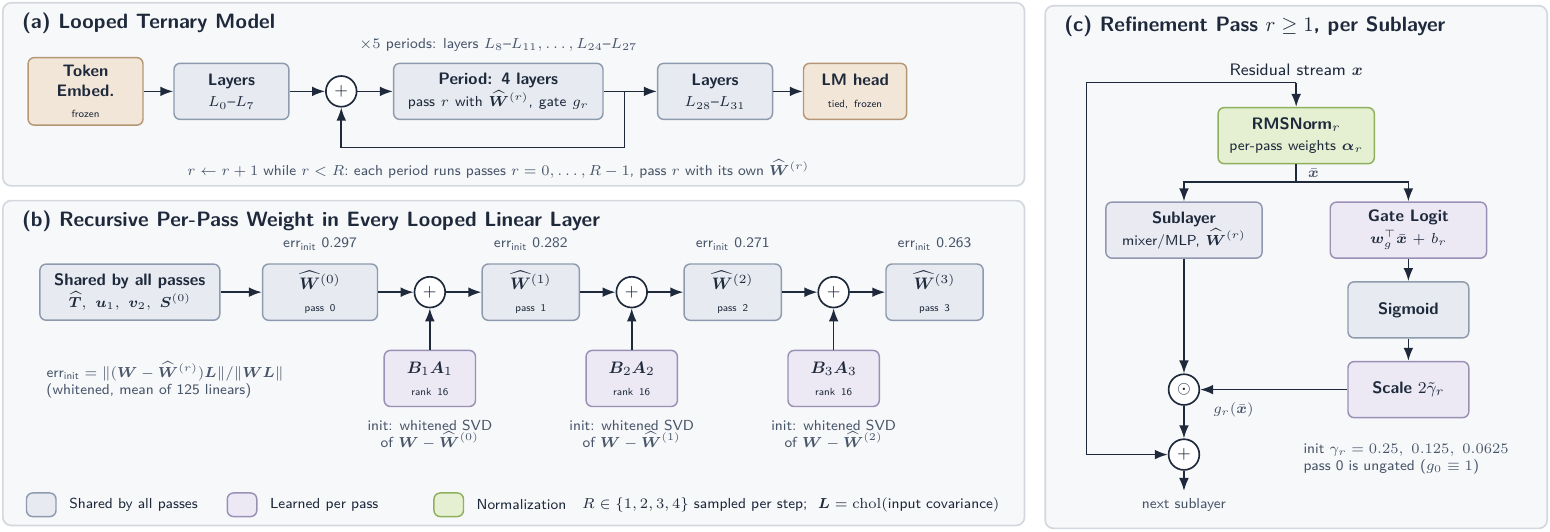}}
    \caption{Architecture of \method{} on Qwen3.5-4B. \textbf{(a)} The frozen embedding, $L_0\text{--}L_7$, $L_{28}\text{--}L_{31}$ and tied LM head run once, while each 4-layer period of $L_8\text{--}L_{27}$ executes passes $r = 0,\dots,R{-}1$ with pass-$r$ weights $\widehat{\bm{W}}^{(r)}$ and token gate $g_r$. \textbf{(b)} In every looped linear layer, $\widehat{\bm{W}}^{(r)} = \widehat{\bm{W}}^{(r-1)} + \bm{B}_r\bm{A}_r$ accumulates rank-16 corrections on top of the shared pass-$0$ weight $\widehat{\bm{W}}^{(0)}$ and is summed prior to a single matrix product; each $\bm{B}_r\bm{A}_r$ is initialized from the activation-whitened SVD of the residual error left by pass $r{-}1$ (mean initial whitened error shown above each pass). \textbf{(c)} One refinement pass ($r \ge 1$) of a mixer or MLP sublayer: a per-pass RMSNorm feeds both the sublayer at $\widehat{\bm{W}}^{(r)}$ and the token gate $g_r(\bar{\bm{x}})$ that scales its residual update; pass $0$ is ungated ($g_0 \equiv 1$).}
    \label{fig:arch}
  \end{center}
  \vskip -0.3in
\end{figure*}

We build on Qwen3.5-4B \citep{qwen2026qwen35} (8.41\,GB in bf16), a 32-layer hybrid decoder of hidden size 2{,}560 organized into eight 4-layer periods: three GatedDeltaNet linear-attention layers \citep{yang2024gated} followed by one gated full-attention layer, with a tied input embedding and LM head ($248{,}320\times 2{,}560$, 1.271\,GB in bf16).
The bf16 checkpoint also serves as the teacher throughout distillation and post-training.

\cref{fig:arch} details the model architecture of \method{}, which converts Qwen3.5-4B into a ternary looped model while performing quantization-aware distillation: it freezes the tied embedding and LM head and replaces every decoder linear layer with a shared ternary core plus a rank-16 skip (\cref{sec:core}); turns each of the five middle periods into a loop of $R$ passes (\cref{fig:arch}a), equipping every extra pass with a recursive low-rank weight correction (\cref{fig:arch}b, \cref{sec:rskip}) and a per-token residual gate (\cref{fig:arch}c, \cref{sec:gate}); and distills across depths $R \in \{1,2,3,4\}$ jointly from the bf16 teacher ($R \le 3$ in phase 2; \cref{sec:pmd,sec:distill}).

\subsection{Ternary Linear Layer}
\label{sec:core}

While the 48 small GatedDeltaNet gate projections, 3.9M parameters, stay in bf16, each of the decoder's 200 large linear layers, $\bm{W} \in \mathbb{R}^{d_{\text{out}}\times d_{\text{in}}}$, is replaced (with threshold $\theta = 0.015$) by
\begin{align}
  &\widehat{\bm{T}} = \operatorname{STE}_{\text{win}}(\bm{W}_{\text{lat}};\,\theta) \in \{+1, 0, -1\}^{d_{\text{out}}\times d_{\text{in}}}, \nonumber \\
  &\widehat{\bm{W}}^{(0)} = \operatorname{diag}(\bm{u}_1)\,\widehat{\bm{T}}\,\operatorname{diag}(\bm{v}_2) + \bm{S}^{(0)}. \label{eq:core}
\end{align}
In the forward pass, a 16-bit latent matrix is thresholded via $\widehat{T}_{ij} = \mathbf{1}[W_{\text{lat},ij} > \theta] - \mathbf{1}[W_{\text{lat},ij} < -\theta]$; the backward pass uses a windowed straight-through estimator, $\partial\widehat{T}_{ij}/\partial W_{\text{lat},ij} = (2\theta)^{-1}\mathbf{1}[|W_{\text{lat},ij}| \le 2.5\theta]$, whose support spans the entire zero bin so zeroed weights can revive.
Here $\bm{u}_1$ and $\bm{v}_2$ are per-row and per-column bf16 scales, and $\bm{S}^{(0)} = \bm{S}_B^{(0)}\bm{S}_A^{(0)}$ is a rank-16 bf16 skip initialized from the activation-whitened SVD of the ternary quantization residual.
About $48\%$ of the ternary weights are zero; packed five trits to a byte, the decoder takes $1.745$ bits per weight including scales and $\bm{S}^{(0)}$ ($2.0$ for \method{}, whose 16-bit loop parameters add $0.116$\,GB; \cref{sec:rskip}).
In looped layers, $\{\widehat{\bm{T}}, \bm{u}_1, \bm{v}_2, \bm{S}^{(0)}\}$ form the pass-$0$ weight $\widehat{\bm{W}}^{(0)}$ shared across all passes.

\subsection{Period-Local Loop and Token Gate}
\label{sec:gate}

As shown in \cref{fig:arch}a, the frozen embedding, early layers $L_0\text{--}L_7$, late layers $L_{28}\text{--}L_{31}$ and tied LM head each run once, whereas each of the five middle periods ($L_8\text{--}L_{27}$) runs passes $r = 0, \dots, R{-}1$ in place before handing its hidden state to the next period.
A single checkpoint thus executes $12 + 20R \in \{32, 52, 72, 92\}$ layer passes for $R \in \{1,2,3,4\}$.
Within a looped period, pass $0$ is the ordinary ungated residual block ($g_0 \equiv 1$) evaluated at $\widehat{\bm{W}}^{(0)}$.
Each refinement pass $r \ge 1$ updates every sublayer (mixer, then MLP) using pass-$r$ weights $\widehat{\bm{W}}^{(r)}$ (\cref{sec:rskip}) and a token gate (\cref{fig:arch}c):
\begin{align}
  \bar{\bm{x}} &= \operatorname{RMSNorm}_{\bm{\alpha}_r}(\bm{x}), \nonumber \\
  \bm{x} &\leftarrow \bm{x} + g_r(\bar{\bm{x}})\,\operatorname{Sub}_{\widehat{\bm{W}}^{(r)}}(\bar{\bm{x}}), \label{eq:gate}
\end{align}
where $\bm{\alpha}_r$ is a per-pass RMSNorm weight vector and $\bar{\bm{x}}$ feeds both $\operatorname{Sub}_{\widehat{\bm{W}}^{(r)}}$ and the scalar gate
$g_r(\bar{\bm{x}}) = 2\tilde\gamma_r\,\sigma\!\big(\bm{w}_g^\top\bar{\bm{x}} + b_r\big)$.
Each sublayer shares one gate vector $\bm{w}_g$ across passes $r \ge 1$ and learns per-pass scalars $b_r$ and $\gamma_r$, initialized at $\bm{w}_g = \bm{0}$, $b_r = 0$ and $\gamma_r = 2^{-(r+1)}$.
Because $2\sigma(0) = 1$, pass $r$ starts as a damped step $g_r(\bar{\bm{x}}) = \gamma_r \in \{0.25, 0.125, 0.0625\}$ (\cref{fig:arch}c) before learning token-wise modulation.
Left unconstrained, deeper-pass gates tend to decay toward zero during distillation (\cref{app:ablations}); we keep passes $r \in \{2,3\}$ active via a smooth floor $\tilde\gamma_r = f_r + \beta^{-1}\operatorname{softplus}(\beta(\gamma_r - f_r))$ with $f_r = \gamma_r(0)/2$ and $\beta = 200$ (while $\tilde\gamma_1 = \gamma_1$).

\subsection{Recursive Per-Pass Weights}
\label{sec:rskip}

\begin{figure}[t]
  \centering
  \includegraphics[width=\columnwidth]{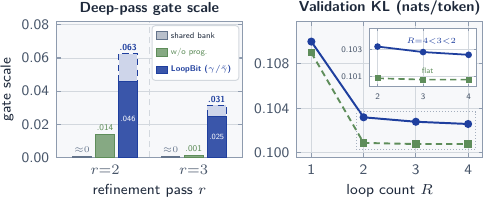}
  \vskip -0.05in
  \caption{Keeping deeper passes active across loop designs. \textbf{Left:} mean deep-pass gate scales on passes $r \in \{2,3\}$ at the end of phase-1 distillation across a shared refinement bank, \method{} without the progressive hinge and gate floor, and \method{} (solid bar: raw parameter $\gamma_r$; dashed cap: floored effective scale $\tilde\gamma_r \ge f_r$; \cref{tab:lineage}). \textbf{Right:} validation KL to the teacher by loop count $R$ after distillation (8 blocks of 32K tokens; inset zooms into $R \in \{2,3,4\}$) for \method{} and the ablation without the progressive hinge and gate floor (\cref{sec:pmd,app:ablations}).}
  \label{fig:rerror}
  \vskip -0.1in
\end{figure}

If refinement passes reuse the same quantized weights, they compute the same sublayer function up to norms and gates, and deeper passes switch off in our ablations (\cref{fig:rerror}, left; \cref{app:ablations}).
\method{} instead gives each pass its own weight by accumulating rank-16 corrections on $\widehat{\bm{W}}^{(0)}$ (\cref{fig:arch}b):
\begin{equation}
  \widehat{\bm{W}}^{(r)} = \widehat{\bm{W}}^{(r-1)} + \bm{B}_r\bm{A}_r = \widehat{\bm{W}}^{(0)} + \textstyle\sum_{j=1}^{r}\bm{B}_j\bm{A}_j, \label{eq:rskip}
\end{equation}
for $r = 1,2,3$, with bf16 factors $\bm{B}_r \in \mathbb{R}^{d_{\text{out}}\times 16}$ and $\bm{A}_r \in \mathbb{R}^{16\times d_{\text{in}}}$ (passes $r > 3$ reuse $\widehat{\bm{W}}^{(3)}$).
Before pass $r$ executes, the terms in \cref{eq:rskip} are summed into $\widehat{\bm{W}}^{(r)}$, so every pass costs a single matrix product just like pass $0$ (\cref{fig:arch}b).

Across passes, $\widehat{\bm{W}}^{(0)}, \dots, \widehat{\bm{W}}^{(3)}$ form partial sums of a correction series.
Each correction $\bm{B}_r\bm{A}_r$ is initialized as the best rank-16 fit, in activation-whitened output space, to the residual error left by pass $r{-}1$: given the input covariance $\bm{C}$ on 16 calibration blocks and $\bm{L} = \operatorname{chol}(\bm{C} + 10^{-2}\,\overline{\operatorname{diag}\bm{C}}\,\bm{I})$,
\begin{align}
  (\bm{W} - \widehat{\bm{W}}^{(r-1)})\bm{L} &= \bm{U}\bm{\Sigma}\bm{V}^\top, \nonumber\\
  \bm{B}_r = \bm{U}_{:16}\bm{\Sigma}_{:16}^{1/2}, \quad
  \bm{A}_r &= \bm{\Sigma}_{:16}^{1/2}\bm{V}_{:16}^\top\bm{L}^{-1}. \label{eq:rinit}
\end{align}
At initialization, the mean whitened weight error across all 125 looped linear layers (25 per period across 5 periods) drops monotonically from $0.297$ at pass $0$ to $0.282$, $0.271$ and $0.263$ at passes $1$--$3$ (\cref{fig:arch}b; \cref{fig:rerror}, left).
The three correction banks add $57.1$M parameters ($0.114$\,GB in bf16); with the per-pass norms and gates, the loop adds $0.116$\,GB over the unlooped ternary model at every $R$.%

\subsection{Multi-Depth Distillation}
\label{sec:pmd}
Distillation samples one loop count $R$ per step ($R \in \{1,2,3,4\}$ in phase 1 and $\{1,2,3\}$ in phase 2; \cref{sec:distill}) and trains the active depths jointly:
\begin{equation}
  \mathcal{L} = \mathcal{L}_{\text{KD}} + \lambda\,\tau(t)\big(\mathcal{L}_{\text{anchor}} + \mu\,\mathcal{L}_{\text{mono}}\big). \label{eq:pmd}
\end{equation}
At $R{=}1$, $\mathcal{L}_{\text{KD}} = \sum_j \operatorname{KL}_1(j)$ is the token-level forward KL to the teacher; for $R \ge 2$, one extra no-grad forward pass at depth $R{-}1$ adds a progressive per-token hinge asking depth $R$ to beat depth $R{-}1$ by $2\%$:
{\small\begin{equation*}
  \mathcal{L}_{\text{KD}} = \sum_j \operatorname{KL}_R(j) + \sum_j \big[\operatorname{KL}_R(j) - 0.98\operatorname{sg}[\operatorname{KL}_{R-1}(j)]\big]_+\ .
\end{equation*}}Both hidden-state terms measure a student state $\bm{h}$ against the teacher's $\bm{t}$ at the same layer via
\begin{equation*}
  d(\bm{h}, \bm{t}) = \tfrac12\,\overline{(\bm{h}-\bm{t})^2} + \tfrac12\operatorname{sg}\big[\,\overline{\bm{t}^2}\,\big]\;\overline{1 - \cos(\bm{h}_j, \bm{t}_j)},
\end{equation*}
where bars average over tokens (and dimensions), scaling the directional cosine term to match the squared error.
Let $\bm{h}_\ell$ be the output of an unlooped layer $\ell \in \{L_0,\dots,L_7, L_{28},\dots,L_{31}\}$ and $\bm{h}_{P,r}$ the output at the end of looped period $P$ after pass $r$, with $d_{P,r} = d(\bm{h}_{P,r}, \bm{t}_P)$. Then
\begin{align*}
  \mathcal{L}_{\text{anchor}} &= \textstyle\sum_\ell d(\bm{h}_\ell, \bm{t}_\ell) + 4 \sum_P \sum_{r=0}^{R-1} \beta_r\, d_{P,r}, \\
  \mathcal{L}_{\text{mono}} &= \textstyle\sum_P \sum_{r=1}^{R-1} \big[d_{P,r} - 0.98\operatorname{sg}[d_{P,r-1}]\big]_+ .
\end{align*}
The pass weights $\beta_r = 2(r{+}1)/(R(R{+}1))$ sum to one and grow linearly so later passes carry more weight toward the period's teacher output $\bm{t}_P$, while the factor $4$ gives each 4-layer period end the weight of four layers.
$\mathcal{L}_{\text{mono}}$ mirrors the progressive KD hinge in hidden space, asking each pass to end at least $2\%$ closer to $\bm{t}_P$ than the pass before (and is zero at $R{=}1$).
Both hidden-state terms are scaled by $\tau(t)$, cosine-annealed from $1$ to $0.05$ over the first $15\%$ of phase-1 steps and held at $0.05$ thereafter (including throughout phase 2) so late training is nearly pure KD, with $\lambda = 40$ ($160$ in the 32K phase, matching the $4\times$ longer blocks) and $\mu = 2.5$.
Supervising only period ends leaves intermediate layers within a period free to specialize; supervising every layer on pass $0$ instead pins it to the teacher and leaves later passes nothing to refine (\cref{app:ablations}).
After distillation, validation KL decreases across passes (\cref{fig:rerror}, right): dropping the progressive hinge and gate floor (\emph{w/o prog.\ loss}) slightly lowers shallow-depth KL but closes the deep gates (\cref{fig:rerror}, left) so $R{=}3$ and $R{=}4$ plateau at $R{=}2$, whereas the full objective maintains $R{=}4 < R{=}3 < R{=}2$ and keeps deeper passes active for RL (\cref{app:ablations}).
The hidden-state terms carry little weight once $\tau = 0.05$: in the trained model, each pass moves the period-end state slightly \emph{away} from $\bm{t}_P$ (relative distance $0.614 \to 0.621 \to 0.625$ in the first period at $R{=}3$ on held-out text) while the output KL still falls, so the loop refines the output distribution rather than tracking the teacher's hidden states.

\section{Loop-Only RL Post-Training}
\label{sec:rl}
Once the distilled ternary model is trained, we can post-train it with reinforcement learning.
Post-training updates only the parameters that the refinement passes read: the corrections $\{\bm{B}_r, \bm{A}_r\}_{r=1}^3$, the per-pass norms $\bm{\alpha}_{r\ge1}$ and the gates.
The shared ternary core with its scales and skip, the unlooped layers and the embedding stay frozen.

\subsection{Reward Design}
A rollout $y$ of length $n$ with cap $c$ gets a task score $s(y) \in [0,1]$ from its domain's checker, applied to the text after \texttt{</think>} (the whole reply in non-thinking mode); a reply that does not close its thinking scores 0.
Math replies score 1 if the last \verb|\boxed{}| is equivalent to the reference answer under a symbolic check, and 0 otherwise.
Code replies score the fraction of the problem's hidden tests (at most 20) that the final program passes in a sandbox without network access, and 0 if there is no program, if it does not compile, or if it repeats the prompt's stub.
An instruction-following reply scores 1 only if every constraint passes in strict mode, and a multiple-choice reply scores 1 if the extracted answer letter is correct.
Chat replies have no checker and receive no task score; only the distillation term below applies to them.
The task reward adds two length terms: a cost on long correct replies and a soft penalty as the reply nears its cap,
{\small
\begin{equation}
  r(y) = s(y)\Big(1 - 0.1\,\frac{n}{c}\Big) - \operatorname{clip}\!\Big(\frac{n - (c - 6144)}{6144}, 0, 1\Big). \label{eq:reward}
\end{equation}
}Each prompt's cap $c$ is drawn from the benchmark budgets of its domain: 16K or 32K tokens for math and code, 16K or 20K for the rest.
Advantages $A_{ig}$ are the group-normalized $r$ within each prompt's 8 rollouts; groups with no spread get no task advantage.

\subsection{Objective and importance weights}
The loss has two clipped policy-gradient terms, each averaged over its own tokens, with truncated importance weights $\rho_t = \min(\tilde\pi_{\text{old}}(y_t)/\tilde\pi_{\text{vLLM}}(y_t), 2)$ that correct for the rollout engine's numerics \citep{shao2024deepseekmath,yu2025dapo}:
\begin{align}
  \mathcal{L}_{\text{RL}} = -\textstyle\sum_t \rho_t \min\!\big(w_t a_t,\, \operatorname{clip}(w_t, 0.8, 1.28)\,a_t\big), \label{eq:dapo}
\end{align}
with $w_t = \pi_\theta(y_t)/\pi_{\text{old}}(y_t)$, once with the task advantage $a_t = A_{ig}$ on verifiable domains and once with an on-policy distillation advantage \citep{agarwal2024gkd}, $a_t = 0.3\cdot\operatorname{clip}(\log p_T(y_t) - \log \pi_{\text{old}}(y_t), \pm 5)$, on every rollout of every domain, $p_T$ the bf16 teacher.
The distillation term pulls the policy back toward the teacher where the reward is silent (chat) or sparse.
Log-probabilities are computed under the sampling distribution, i.e.\ after the presence penalty and temperature, exactly as the rollout engine samples.

\subsection{LoopCD-Guided Rollouts}
\label{sec:loopcd}
All rollouts and updates use $R{=}3$.
$R{=}3$ is also the loop count at which we deploy; \cref{sec:c5} evaluates the trained model at every $R$.

\luo{LoopCD-Hidden \citep{liu2026loopcd} uses a loop's first pass as a built-in weak reference to guide its final state before the post-loop layers, acting via final normalization as directional token re-ranking on uncertain decisions.}
For each period, with $\bm{s}_0$ the residual stream after its first pass and $\bm{s}_R$ after its final pass, the next block receives the guided state at guidance strength $\omega \ge 0$ ($\omega{=}0$ is unguided):
\begin{equation}
  \tilde{\bm{s}}_R = \bm{s}_R + \omega\,(\bm{s}_R - \bm{s}_0). \label{eq:loopcd}
\end{equation}
By \cref{eq:rskip}, the guidance vector $\bm{s}_R - \bm{s}_0$ is the net effect of the loop's correction series, and applying \cref{eq:loopcd} costs no extra compute (measured: $1.03\times$ unguided throughput).
\luo{In autoregressive generation, large fixed guidance ($\omega{=}1$) overshoots close decisions and drifts on untrained trajectories \citep{liu2026loopcd}.
We therefore decode each prompt's 8 rollouts across unguided and guided strengths, $\omega = 0$ ($\times 2$), $0.5$ ($\times 4$) and $1$ ($\times 2$),} and the learner scores every rollout at its own $\omega$ with gradient through both $\bm{s}_0$ and $\bm{s}_R$, keeping RL on-policy for each guidance strength and applying the distillation term to the distribution each rollout was sampled from.
Advantages are normalized across the whole group, so guided rollouts compete directly against unguided ones.

\section{Experimental Setup}
\label{sec:setup}

\subsection{Models and Sizes}
\label{sec:models}

\Cref{tab:models} summarizes the models we compare.
All ternary models share the core of \cref{sec:core}, and the frozen tied embedding uses group-64 affine quantization (one bf16 scale and offset per 64 weights) at 6 bits (\texttt{e6}, $6.5$\,bpw) or 4 bits (\texttt{e4}).
Looped models default to $R{=}3$ (72 passes) with \texttt{e6}; \method{} w/o progressive loss omits the progressive hinge, gate floor and deeper $R$ sampling (\cref{app:ablations}).
We serve all models in vLLM \citep{kwon2023vllm} on materialized bf16 weights.
\begin{table}[h]
  \caption{Models and storage sizes (GB, $10^9$ bytes). Non-embedding weights take $0.788$\,GB (unlooped) or $0.904$\,GB (looped, invariant to $R$); the frozen group-64 embedding adds $0.517$\,GB (\texttt{e6}) or $0.358$\,GB (\texttt{e4}) vs.\ $1.271$\,GB in bf16 (sums can differ by $0.001$ from rounding). The teacher's $8.41$\,GB counts its language-model weights only (the checkpoint's vision encoder and MTP head are not included).}
  \vskip -1em
  \label{tab:models}
  \begin{center}
  \begin{small}
  \resizebox{\columnwidth}{!}{%
  \begin{tabular}{l l c rr}
    \toprule
    \textbf{Model} & \textbf{Training} & \textbf{Passes} & \textbf{\texttt{e6}} & \textbf{\texttt{e4}} \\
    \midrule
    Qwen3.5-4B (bf16) & Dense teacher & 32 & \multicolumn{2}{c}{8.41 (bf16)} \\
    \midrule
    Unlooped ternary model & General KD & 32 & 1.304 & 1.145 \\
    \method{} w/o progressive loss & No hinge / floor & 32--92 & 1.420 & 1.261 \\
    \method{} & General KD (\cref{sec:pmd}) & 32--92 & 1.420 & 1.261 \\
    \method{} (distilled) & + Code KD (\cref{sec:distill}) & 32--92 & 1.420 & 1.261 \\
    \textbf{\method{} + RL} & \textbf{+ Loop-only RL (\cref{sec:posttrain})} & \textbf{32--92} & \textbf{1.420} & \textbf{1.261} \\
    \bottomrule
  \end{tabular}%
  }
  \end{small}
  \end{center}
  \vskip -1em
\end{table}

\subsection{Distillation}
\label{sec:distill}
The general distillation corpus comprises 2.92B decontaminated tokens across 12 domains: teacher replies on reasoning, code, tool-use, instruction-following and chat prompts (62\%), plus web text, Wikipedia and conversations (38\%; \cref{app:data,tab:data}).
\method{} trains with zero-weight-decay AdamW in two phases at global batch 8: phase 1 runs two epochs ($5.84$B tokens, $89{,}124$ steps) on 8K-token blocks with $P(R{=}1..4) = (0.15, 0.25, 0.30, 0.30)$ under a warmup-stable-decay learning rate schedule ($2\%$ linear warmup to $1.5{\times}10^{-5}$, constant plateau, then cosine decay to $0$ over the last $25\%$); phase 2 branches from the pre-decay checkpoint (step $66{,}843$, $4.38$B tokens) for $1.17$B tokens ($4{,}456$ steps) on 32K-token whole-document blocks with $P(R{=}1..3) = (0.20, 0.45, 0.35)$ and a $2\%$ linear warmup to $8{\times}10^{-6}$ followed by cosine decay to $0$. 
The unlooped control is trained on the same data and token budgets, but at global batch 6 with its learning rate decayed over the last $20\%$ (\cref{fig:curves}).
\method{}'s phase 1 branches from the w/o-progressive run (\cref{app:ablations}) at step $14{,}000$ ($0.92$B tokens); the progressive hinge, gate floor and the $R$ weights above apply from there.

\subsection{Post-Training}
\label{sec:posttrain}

\paragraph{Prompts.}
Each RL step draws 32 prompts, in fixed numbers per domain: 12 math, 7 competition code, 3 function-level code, 4 instruction following, 3 multiple choice and 3 chat (\cref{tab:rlpool}).
All pools are decontaminated against every reported benchmark by exact match and 13-word passages.
Math prompts are 8{,}000 problems with a single verifiable answer, profiled once on \method{} with 8 rollouts each at $R{=}1$ and $R{=}3$ and a 16K-token cap.
Prompts that $R{=}1$ solves at least 7 times out of 8 are dropped as too easy, and so are 95\% of those that neither loop count ever solves.
The rest form three difficulty strata: a \emph{medium} stratum of prompts that $R{=}1$ solves in 1 to 6 of 8 rollouts, and two harder strata that hold the \emph{loop-solvable} prompts (never solved at $R{=}1$ but at least once at $R{=}3$) and the 5\% of unsolved prompts that are kept.
Each step draws four prompts from each stratum.
A prompt whose group reaches at least 7 of 8 correct moves to the next easier stratum, and leaves the pool from the easiest one, while a prompt that scores 0 of 8 twice moves to a harder stratum; by step 150, 356 prompts had been retired and 241 moved to an easier stratum.
Code prompts are drawn uniformly from the training split of the competition pool (\cref{sec:distill}) and from 89{,}898 function-level problems with hidden asserts.
Instruction-following prompts carry one to five IFEval-style constraints, restricted to the constraint types our checker implements.
Multiple-choice and chat prompts are answered half with thinking on and half with thinking off, so that both modes are trained; all other domains use thinking.

\paragraph{Rollouts and optimization.}
Each prompt gets a group of $G{=}8$ rollouts at temperature $0.6$ and presence penalty $1.5$, at $\omega$ values mixed as described in \cref{sec:loopcd}.
RL starts from \method{} (distilled) and runs 150 steps with AdamW (weight decay $0$, 4 minibatches per step), warming up linearly over 10 steps to a constant learning rate of $10^{-4}$ on 8 B300 GPUs (about 6.2 minutes per step).

\paragraph{Checkpoint selection.}
The checkpoint rule was fixed before any benchmark run.
Every 25 steps, held-out math (AIME 2022--24 and MATH Levels 4--5 not in the pool) and code (MBPP and 300 held-out competition problems) are scored at $\omega{=}0$.
The first checkpoint with a paired gain on math or code (95\% CI above 0), teacher KL up less than $5\%$ and neither area down more than 2 points is benchmarked, and a later one replaces it only if its mean gain is at least 2 points higher.
This picks step 75 (math $+4.8$, code $+4.8$, teacher KL of the unguided model on held-out distillation text $+0.9\%$), which we report as \method{} + RL.
We found that 100 of the 300 held-out competition problems have a near copy in the RL competition pool (5-gram overlap); on the 200 clean problems the step-75 gain is unchanged ($+6.0$, 95\% CI $[-0.5, +12.0]$; \cref{app:data}), and all reported benchmarks are decontaminated against every training pool.
\luo{The decoding strength was not fixed in advance: our plan named $\omega{=}0.5$ for the benchmark, but held-out checks at $\omega \in \{0, 0.5, 1, 1.5\}$ found $\omega{=}0.5$ the weakest at step 75 and $\omega{=}1$ the strongest, so we report $\omega{=}0$ and $\omega{=}1$, both chosen before benchmarking.
The acceptance criteria were fixed in advance: no benchmark of the thinking core, AIME, LiveCodeBench or the non-thinking core with a paired 95\% CI below 0, and $+1.5$ thinking core or $+4$ AIME.
An unselected later checkpoint (step 125) serves as a robustness check.}\vspace{-0.4em}
\subsection{Evaluation}
\label{sec:eval}

\paragraph{Benchmarks.}
We evaluate in thinking mode (presence penalty $1.5$, temperature $0.6$, top-$p$ $0.95$, top-$k$ $20$) with per-benchmark token budgets of 16K (MMLU-Redux, GSM8K, MuSR), 20K (IFEval, IFBench, $\tau^2$-bench, BFCL v3, MBPP+), 30K (HumanEval+) and $81{,}920$ (MATH-500, AIME, LiveCodeBench v6).

A Qwen3.8-27B model (non-thinking, temperature 0) judges MATH-500 and AIME answers, extracts MMLU-Redux, MuSR and GSM8K answers when rule-based parsing fails, and plays the simulated user in $\tau^2$-bench; code is scored by sandboxed tests, IFEval (strict) and IFBench (loose) by their rule checkers, and BFCL v3 by its official checker and hierarchical overall score.

We report four averages: the \emph{thinking core} averages MMLU-Redux, GSM8K, MATH-500, HumanEval+, MBPP+ and IFEval; \emph{AIME 25/26} averages the two AIME years; the \emph{agentic \& reasoning} average covers BFCL v3, IFBench, MuSR and $\tau^2$-bench; LiveCodeBench v6 is reported on its own; and the \emph{non-thinking core} averages the same six benchmarks as the thinking core, run with the model card's non-thinking sampling at a 16K budget.
MATH-500, HumanEval+ and MBPP+ use 4 samples per problem and AIME 2025 and 2026 use 8, with independent seeds per repeat.
Differences between two models are paired bootstrap 95\% intervals over problems (10{,}000 resamples); for BFCL v3 the difference and interval are of its hierarchical overall score (problems resampled within each category). Differences are computed before rounding, so they can differ by $0.1$ from the difference of the rounded scores. In tables, $\blacktriangle$ and $\blacktriangledown$ mark intervals that exclude 0, and we call such differences significant.

\section{Results}
\label{sec:results}

\luo{We compare looped and unlooped distillation (\cref{sec:c1}), then loop-only RL (\cref{sec:c3}), explain why LoopCD helps only after RL (\cref{sec:c4}), and evaluate every loop count (\cref{sec:c5}).}

\begin{table*}[t]
  \caption{\luo{Full progression from single-pass execution (unlooped ternary $1.304$\,GB; $R{=}1$, one pass) to \method{} ($R{=}3$, $72$ passes, $1.420$\,GB) before and after loop-only RL (step 75), unguided ($\omega{=}0$) and with LoopCD ($\omega{=}1$). Paired differences ($\Delta$, 95\% bootstrap CI; $\blacktriangle$/$\blacktriangledown$: CI excludes 0; computed before rounding) are vs.\ \method{} (distilled) at $\omega{=}0$; bf16 ($8.41$\,GB) is for reference. \emph{Unlooped}: distilled on the general data only (no phase-2 code data, no RL; the controlled comparison is \cref{tab:c1}). \emph{$R{=}1$ (frozen)}: the RL checkpoint run with one pass, i.e.\ only the pass-0 weights, which loop-only RL leaves bit-identical. LoopCD on the distilled model is in \cref{tab:cdbefore}.}}
  \label{tab:c3}
  \vspace{-1em}
  \begin{center}
  \begin{small}
  \resizebox{\textwidth}{!}{%
  \begin{tabular}{l r r r r rl rl}
    \toprule
     & & \multicolumn{2}{c}{\textbf{Single-pass ($32$ passes)}} & \textbf{Before RL} & \multicolumn{4}{c}{\textbf{\method{} + RL ($R{=}3$, step 75)}} \\
    \cmidrule(lr){3-4} \cmidrule(lr){5-5} \cmidrule(lr){6-9}
    \textbf{Benchmark} & \textbf{bf16} & \textbf{Unlooped} & \textbf{$R{=}1$ (frozen)} & \textbf{\method{} (dist.)} & \textbf{$\omega{=}0$} & \textbf{$\Delta$ vs.\ dist.} & \textbf{$\omega{=}1$} & \textbf{$\Delta$ vs.\ dist.} \\
    \midrule
    \multicolumn{9}{l}{\textit{Thinking}} \\
    MMLU-Redux & 88.8 & 75.7 & 75.5 & 76.4 & 78.0 & $+1.6$ [$+0.7$, $+2.6$] $\blacktriangle$ & 77.3 & $+0.9$ [$0.0$, $+1.9$] \\
    GSM8K & 96.1 & 92.1 & 91.7 & 94.8 & 93.6 & $-1.1$ [$-2.3$, $-0.1$] $\blacktriangledown$ & 94.2 & $-0.5$ [$-1.6$, $+0.5$] \\
    MATH-500 ($\times4$) & 98.1 & 80.5 & 77.9 & 83.2 & 84.8 & $+1.6$ [$-0.1$, $+3.3$] & 84.9 & $+1.8$ [$+0.1$, $+3.4$] $\blacktriangle$ \\
    HumanEval+ ($\times4$) & 88.7 & 70.3 & 70.9 & 74.1 & 77.7 & $+3.7$ [$+0.6$, $+6.7$] $\blacktriangle$ & 78.5 & $+4.4$ [$+1.1$, $+7.8$] $\blacktriangle$ \\
    MBPP+ ($\times4$) & 87.6 & 76.2 & 75.7 & 78.5 & 80.1 & $+1.6$ [$-0.3$, $+3.6$] & 80.6 & $+2.1$ [$0.0$, $+4.2$] \\
    IFEval & 83.5 & 72.6 & 72.3 & 73.0 & 75.8 & $+2.8$ [$-1.1$, $+6.7$] & 76.9 & $+3.9$ [$+0.2$, $+7.8$] $\blacktriangle$ \\
    \textbf{Thinking core (6)} & \textbf{90.5} & \textbf{77.9} & \textbf{77.3} & \textbf{80.0} & \textbf{81.7} & $\bm{+1.7}$ [$+0.7$, $+2.6$] $\blacktriangle$ & \textbf{82.1} & $\bm{+2.1}$ [$+1.1$, $+3.1$] $\blacktriangle$ \\
    \addlinespace[3pt]
    AIME 2025 ($\times8$) & 74.6 & 24.6 & 22.9 & 25.0 & 29.2 & $+4.2$ [$-2.5$, $+11.2$] & 36.2 & $+11.2$ [$+4.6$, $+18.8$] $\blacktriangle$ \\
    AIME 2026 ($\times8$) & 79.6 & 20.8 & 21.2 & 29.2 & 33.3 & $+4.2$ [$+0.4$, $+8.3$] $\blacktriangle$ & 30.8 & $+1.7$ [$-2.9$, $+6.2$] \\
    \textbf{AIME 25/26} & \textbf{77.1} & \textbf{22.7} & \textbf{22.1} & \textbf{27.1} & \textbf{31.2} & $\bm{+4.2}$ [$+0.2$, $+8.3$] $\blacktriangle$ & \textbf{33.5} & $\bm{+6.5}$ [$+2.3$, $+11.0$] $\blacktriangle$ \\
    LiveCodeBench v6 & 54.3 & 15.4 & 22.3 & 24.0 & 25.7 & $+1.7$ [$-2.3$, $+5.7$] & 22.3 & $-1.7$ [$-6.3$, $+2.9$] \\
    \addlinespace[3pt]
    BFCL v3 & 65.8 & 55.7 & 54.4 & 55.7 & 58.1 & $+2.5$ [$+1.2$, $+3.7$] $\blacktriangle$ & 59.5 & $+3.9$ [$+2.5$, $+5.2$] $\blacktriangle$ \\
    IFBench & 53.7 & 34.3 & 31.7 & 33.3 & 38.0 & $+4.7$ [$-0.7$, $+10.0$] & 42.0 & $+8.7$ [$+3.3$, $+14.0$] $\blacktriangle$ \\
    MuSR & 62.8 & 62.2 & 64.0 & 61.9 & 67.2 & $+5.3$ [$+2.2$, $+8.3$] $\blacktriangle$ & 65.0 & $+3.0$ [$+0.1$, $+6.0$] $\blacktriangle$ \\
    $\tau^2$-bench & 77.3 & 19.1 & 16.2 & 23.7 & 22.7 & $-1.1$ [$-6.8$, $+4.3$] & 36.3 & $+12.6$ [$+6.8$, $+18.3$] $\blacktriangle$ \\
    \textbf{Agentic \& reasoning (4)} & \textbf{64.9} & \textbf{42.8} & \textbf{41.6} & \textbf{43.7} & \textbf{46.5} & $\bm{+2.8}$ [$+0.7$, $+4.9$] $\blacktriangle$ & \textbf{50.7} & $\bm{+7.0}$ [$+4.9$, $+9.2$] $\blacktriangle$ \\
    \midrule
    \multicolumn{9}{l}{\textit{Non-thinking}} \\
    MMLU-Redux & 87.8 & 73.2 & 73.2 & 74.5 & 75.8 & $+1.2$ [$+0.2$, $+2.3$] $\blacktriangle$ & 76.9 & $+2.3$ [$+1.3$, $+3.3$] $\blacktriangle$ \\
    GSM8K & 92.7 & 87.6 & 85.5 & 87.9 & 90.0 & $+2.1$ [$+0.5$, $+3.7$] $\blacktriangle$ & 90.5 & $+2.7$ [$+1.0$, $+4.3$] $\blacktriangle$ \\
    MATH-500 & 96.2 & 76.2 & 79.2 & 83.6 & 85.2 & $+1.6$ [$-2.0$, $+5.2$] & 87.6 & $+4.0$ [$+0.8$, $+7.4$] $\blacktriangle$ \\
    HumanEval+ ($\times4$) & 76.1 & 61.7 & 60.5 & 63.0 & 67.4 & $+4.4$ [$+1.5$, $+7.5$] $\blacktriangle$ & 71.0 & $+8.1$ [$+4.7$, $+11.6$] $\blacktriangle$ \\
    MBPP+ ($\times4$) & 83.1 & 71.5 & 71.2 & 72.7 & 73.7 & $+1.0$ [$-0.7$, $+2.6$] & 74.7 & $+2.1$ [$+0.1$, $+4.1$] $\blacktriangle$ \\
    IFEval & 82.4 & 70.8 & 68.6 & 71.2 & 68.6 & $-2.6$ [$-5.5$, $+0.6$] & 70.6 & $-0.6$ [$-3.7$, $+2.6$] \\
    \textbf{Non-thinking core (6)} & \textbf{86.4} & \textbf{73.5} & \textbf{73.0} & \textbf{75.5} & \textbf{76.8} & $\bm{+1.3}$ [$+0.3$, $+2.3$] $\blacktriangle$ & \textbf{78.6} & $\bm{+3.1}$ [$+2.0$, $+4.2$] $\blacktriangle$ \\
    \bottomrule
  \end{tabular}%
  }
  \end{small}
  \end{center}
  \vskip -0.15in
\end{table*}

\subsection{Looped vs.\ Unlooped Before RL}
\label{sec:c1}
\begin{figure}[h]
  \centering
  \includegraphics[width=0.96\columnwidth]{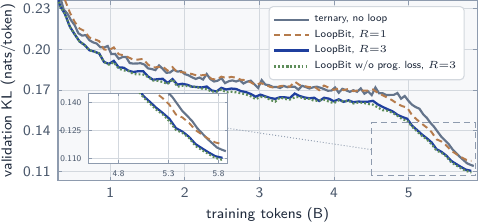}
  \vskip -0.5em
  \caption{First-phase distillation curves (8K-token blocks, 2 epochs): validation KL to the teacher on 32 held-out blocks against training tokens (inset zooms into the $4.5$--$5.84$B decay window). The looped model is evaluated at $R{=}1$ and $R{=}3$ from the same checkpoint. The unlooped model used global batch 6 and decays its learning rate from 4.7B tokens; the looped models use batch 8 and decay from 4.4B tokens, so the curves are compared at matched tokens, not matched schedules.}
  \label{fig:curves}
  \vskip -0.5em
\end{figure}

\begin{figure}[h]
  \centering
  \includegraphics[width=0.95\columnwidth]{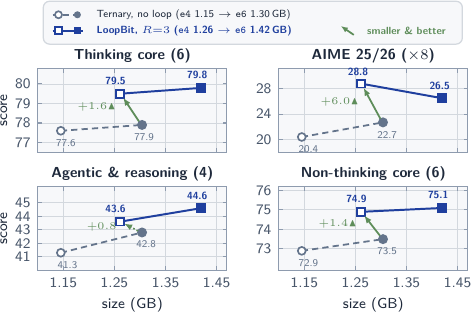}
  \vskip -0.5em
  \caption{\method{} ($R{=}3$) vs.\ the unlooped ternary model on the general data, with \texttt{e6} (\tianchi{filled}) and \texttt{e4} (\tianchi{open}) embeddings. \method{} \texttt{e4} (1.261\,GB) is smaller than unlooped \texttt{e6} (1.304\,GB\tianchi{; green arrows show \method{} \texttt{e4} minus unlooped \texttt{e6}, $\blacktriangle$: paired 95\% CI excludes 0; \cref{tab:c1}}).}
  \label{fig:c1}
  \vskip -0.5em
\end{figure}

On the training, \method{} and the unlooped ternary model share the core, the data and the two-phase token budget (per-benchmark results in \cref{tab:c1}).
After the first 0.15B tokens, \method{} at $R{=}3$ has lower validation KL than the unlooped model at every matched-token evaluation, while its first pass alone ends slightly above it ($0.118$ vs.\ $0.114$), since the shared core is trained for the looped path (\cref{fig:curves}).
\luo{Without the progressive hinge and gate floor, phase-1 KL is slightly lower but the deep gates close (\cref{app:ablations}).}
\luo{On the benchmarks (\cref{fig:c1}), \method{} at \texttt{e6} ($1.42$\,GB) is significantly better than the unlooped model ($1.30$\,GB) on the thinking core ($+1.9$), AIME ($+3.8$) and non-thinking core ($+1.6$); the agentic \& reasoning average and LiveCodeBench are higher but not significantly.
With a 4-bit embedding, \method{} ($1.26$\,GB) is $3.3\%$ smaller than the unlooped \texttt{e6} model and keeps all three significant gains ($+1.6$, $+6.0$, $+1.4$).
The 4-bit embedding costs nothing on the averages but $5.7$ points on LiveCodeBench.}

\subsection{Looped vs.\ Single-Pass After Loop-Only RL}
\label{sec:c3}

\luo{\Cref{tab:c3} tracks the progression from single-pass execution to \method{} + RL.
Phase-2 competition-code traces lift LiveCodeBench from $19.4$ to $24.0$ and leave the other averages within $1.0$ point, giving \method{} (distilled) (\cref{app:c1}).
Loop-only RL then trains only the 16-bit refinement passes, so the single-pass model stays bit-identical, and the unguided model's teacher KL rises by only $0.9\%$.

Decoded unguided ($\omega{=}0$), the RL checkpoint improves all four averages significantly, with one significant single-benchmark loss (GSM8K, $-1.1$).
With LoopCD ($\omega{=}1$), which does not help before RL (\cref{app:cdbefore}), it improves them further: $+2.1$ thinking core, $+6.5$ AIME, $+7.0$ agentic \& reasoning and $+3.1$ non-thinking core, with no significant loss on any of the 19 benchmarks; the unselected step 125 shows the same pattern.
RL also widens the lead of the looped mode over the single-pass mode of the same file, from $3.4$ to $4.8$ thinking-core points; the widening is significant on the core, agentic and non-thinking averages but not on AIME ($7.1 \to 11.5$; \cref{app:depth}).}

\subsection{LoopCD Extrapolates the RL Update}
\label{sec:c4}
\begin{figure}[t]
  \centering
  \includegraphics[width=\columnwidth]{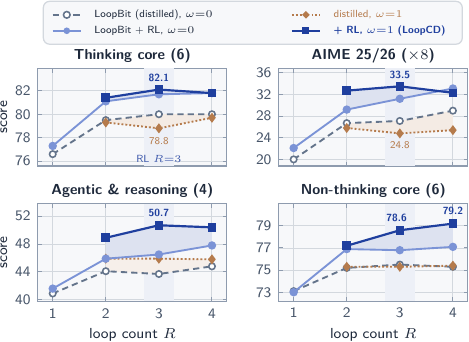}
  \vskip -0.03in
  \caption{\tianchi{All four benchmark averages across loop counts $R \in \{1,2,3,4\}$ for \method{} (distilled) and \method{} + RL (step 75), unguided ($\omega{=}0$) and with LoopCD guidance ($\omega{=}1$; undefined at $R{=}1$). Shaded bands show the guidance effect ($\omega{=}1$ vs.\ $\omega{=}0$) before RL (orange) and after RL (blue); RL trains only at $R{=}3$ (vertical band). Paired differences in \cref{tab:c3,tab:depth,tab:cdbefore}.}}
  \label{fig:depth}
  \vskip -0.08in
\end{figure}

\begin{figure}[h]
  \centering
  \includegraphics[width=\columnwidth]{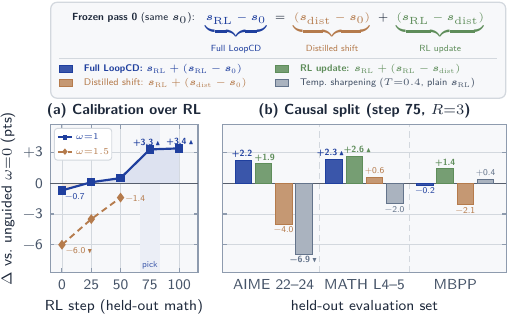}
  \vskip -0.03in
  \caption{\tianchi{Calibration and causal split of LoopCD guidance ($R{=}3$). \textbf{(a)} Within-checkpoint guidance effect ($\omega$ minus $\omega{=}0$) on held-out math over RL steps ($\omega{=}1.5$ is unseen in training; \cref{app:loopsplit}). \textbf{(b)} Running the distilled and RL loop branches from the shared frozen $\bm{s}_0$ splits $\bm{s}_{\mathrm{RL}}-\bm{s}_0$ into the distilled shift and the RL update (step 75, 4 seeds; $T{=}0.4$ control, 2 seeds; $\blacktriangle$/$\blacktriangledown$: paired 95\% CI vs.\ plain $\bm{s}_{\mathrm{RL}}$ excludes 0). Extrapolating the RL update alone matches full LoopCD (and replicates at step 125 within $0.8$ points across all three sets; \cref{tab:loopsplit}), whereas the distilled shift and lower temperature hurt AIME.}}
  \label{fig:loopsplit}
  \vskip -0.10in
\end{figure}

\luo{The shaded bands in \cref{fig:depth} show the guidance effect, $\omega{=}1$ minus $\omega{=}0$ on the same weights.
Before RL it is negative on the thinking core and AIME at every $R \ge 2$, as fixed guidance overshoots \citep{liu2026loopcd}; after RL it is positive on all four averages, significantly on agentic \& reasoning and the non-thinking core (\cref{app:depth}).

Because RL leaves the first pass frozen, the shift that LoopCD extrapolates splits exactly into the distilled loop's shift and the RL update,
\begin{equation*}
  \bm{s}_{\text{RL}} - \bm{s}_0 = (\bm{s}_{\text{dist}} - \bm{s}_0) + (\bm{s}_{\text{RL}} - \bm{s}_{\text{dist}}),
\end{equation*}
where $\bm{s}_{\text{dist}}$ is the distilled passes' output from the same $\bm{s}_0$.
\tianchi{As RL accumulates this update, within-checkpoint $\omega{=}1$ guidance on held-out math turns from $-0.7$ to $+3.3\blacktriangle$ by step 75 while unseen $\omega{=}1.5$ stops overshooting (\cref{fig:loopsplit}a).}
Decoding with both branches run from the same $\bm{s}_0$ (\cref{app:loopsplit}), extrapolating the RL update alone reproduces LoopCD's gain within $0.8$ points in all six checkpoint-and-set cells of a held-out check, whereas extrapolating the distilled shift alone gives no gain and costs AIME (\tianchi{\cref{fig:loopsplit}b, }\cref{tab:loopsplit}).
After loop-only RL, LoopCD is thus an extrapolation of the RL update in activation space at no extra compute, the analogue of weight-space extrapolation \citep{zheng2024expo}; before RL there is no update to extrapolate.
Lower sampling temperatures do not reproduce the gain (\tianchi{\cref{fig:loopsplit}b, }\cref{app:loopsplit}), and guidance moves the model further from the teacher (\cref{app:loopsplit}); whether the mixed-$\omega$ rollouts are needed is open, as we ran no $\omega{=}0$-only RL.}

\subsection{Depth of Looping Gains}
\label{sec:c5}

\luo{\Cref{fig:depth} and \cref{tab:depth} evaluate both models at $R \in \{1,2,3,4\}$.
Before RL, one refinement pass captures the depth gain: from $R{=}1$ to $R{=}2$ the distilled model gains $2.9$ core and $6.7$ AIME points, then plateaus.
After RL, $R{=}1$ runs only the frozen pass-$0$ weights and matches the distilled model within sampling noise, while at every $R \ge 2$ the RL model is significantly better on both cores, and with LoopCD also on AIME and agentic \& reasoning.
The fourth pass ($R{=}4$), which neither phase 2 nor RL updates, keeps these gains, and at $\omega{=}1$, $R{=}2$ is on par with $R{=}3$ on the thinking core and AIME with $72\%$ of the passes (\cref{app:depth}).}

\section{Related Work}
\label{sec:related}

\textbf{Low-bit LLMs.}
Second-order and codebook PTQ work well at 3--4 bits \citep{frantar2022gptq,lin2023awq,tseng2024quip,egiazarian2024aqlm}.
Below 2 bits models are trained quantized, with ternary weights \citep{ma2024era,wu2025bitnet} or binary factorizations \citep{lee2025littlebit}.
Low-bit reasoning models lose accuracy and inflate their traces \citep{lian2026inflation,alimaskina2026extreme}; \citet{alimaskina2026extreme} recover with full-precision fallback, while \method{} stays low-bit and spends the recovered capacity on depth.

\textbf{Looped transformers.}
Latent recurrence adds depth at a fixed parameter count \citep{dehghani2018universal,hao2024coconut,geiping2025recurrent,zhu2025virtual,bae2024relaxed}.
It underlies looped LLMs trained from scratch \citep{fishman2026dory} and full-precision upcycling \citep{chen2026uploop,park2026loopus}; \textsc{LoopQuant} \citep{zhao2026loopquant}, \textsc{Loopy} \citep{li2026loopy} and \citet{li2026feedback} quantize models that are already looped.
LoopCD \citep{liu2026loopcd} is training-free contrastive decoding for looped models; we train the loop so that it pays.

\textbf{RL post-training.}
We build on GRPO and DAPO \citep{shao2024deepseekmath,yu2025dapo} and on-policy distillation \citep{agarwal2024gkd}, restricted to the 16-bit loop parameters of a low-bit model.

\section{Limitations}
\label{sec:limits}

\luo{Recovery remains partial: \method{} + RL reaches $91\%$ of bf16's thinking core ($82.1$ vs.\ $90.5$) but $43\%$ on AIME ($33.5$ vs.\ $77.1$).
Served on materialized bf16 weights, looping slows per-token decoding ($2.3\times$ at $R{=}3$, $1.7\times$ at $R{=}2$, partially offset by shorter looped traces); packed ternary kernels, cross-pass KV-cache sharing \citep{fishman2026dory} and self-speculative decoding from early passes \citep{cho2026loopspec,liu2026loopahead} offer natural paths to close this latency gap.
We study a single 4B hybrid model with one RL seed, and several controls remain open: an unlooped model distilled on the same phase-2 code data and post-trained with the same 16-bit RL on its rank-16 skips $\bm{S}^{(0)}$ (so the post-RL comparison with the unlooped model in \cref{sec:c3} combines looping, data and RL); an unguided-only ($\omega{=}0$) RL run (\cref{sec:c4}); and the final RL recipe applied to the model trained without the progressive hinge and gate floor, which distills to a higher thinking core (\cref{app:ablations}).}

\section*{Impact Statement}

This paper advances extreme compression and test-time compute for reasoning language models. Strong reasoning at about 1.4\,GB lowers hardware requirements, energy use and cloud dependence, and makes local, private deployment possible. The same lower requirements make capable models easier to run on unmonitored hardware. Our models are distilled from the bf16 Qwen3.5-4B model, inherit its safety alignment, and add no capabilities beyond it.

\bibliography{references}

@misc{qwen2026qwen35,
  title        = {{Qwen3.5}: Towards Native Multimodal Agents},
  author       = {{Qwen Team}},
  month        = {February},
  year         = {2026},
  howpublished = {\url{https://qwen.ai/blog?id=qwen3.5}}
}

@inproceedings{kwon2023vllm,
  title     = {Efficient Memory Management for Large Language Model Serving with {PagedAttention}},
  author    = {Kwon, Woosuk and Li, Zhuohan and Zhuang, Siyuan and Sheng, Ying and Zheng, Lianmin and Yu, Cody Hao and Gonzalez, Joseph E. and Zhang, Hao and Stoica, Ion},
  booktitle = {Proceedings of the 29th Symposium on Operating Systems Principles (SOSP)},
  pages     = {611--626},
  year      = {2023}
}

@inproceedings{lee2025littlebit,
  title     = {{LittleBit}: Ultra Low-Bit Quantization via Latent Factorization},
  author    = {Lee, Banseok and Kim, Dongkyu and You, Youngcheon and Kim, Youngmin},
  booktitle = {Advances in Neural Information Processing Systems (NeurIPS)},
  year      = {2025}
}

@article{fishman2026dory,
  title   = {{Dory1.0-4B}: A Looped Normalized-{GPT}},
  author  = {Fishman, Maxim and Sun, Simeng and Acharya, Shantanu and Ladhak, Faisal and Chmiel, Brian and Serano, Santiago Akle and Banner, Ron and Ginsburg, Boris and Puvvada, Krishna C.},
  journal = {arXiv preprint arXiv:2611.03998},
  year    = {2026},
  url     = {https://arxiv.org/abs/2611.03998}
}

@article{chen2026uploop,
  title   = {{UpLoop}: Upcycling Large Language Models with Gated Loop},
  author  = {Chen, Tieyuan and Liu, Huabin and Zhang, Yingtao and Li, Shijie and Pan, Tengyu and Lin, Weiyao and Li, Jianguo},
  journal = {arXiv preprint arXiv:2610.25004},
  year    = {2026},
  url     = {https://arxiv.org/abs/2610.25004}
}

@article{park2026loopus,
  title   = {{LoopUS}: Recasting Pretrained {LLMs} into Looped Latent Refinement Models},
  author  = {Park, Taekhyun and Lee, Yongjae and Kim, Dohee and Bae, Hyerim},
  journal = {arXiv preprint arXiv:2605.11011},
  year    = {2026},
  url     = {https://arxiv.org/abs/2605.11011}
}

@inproceedings{bae2024relaxed,
  title     = {Relaxed Recursive {Transformers}: Effective Parameter Sharing with Layer-wise {LoRA}},
  author    = {Bae, Sangmin and Fisch, Adam and Harutyunyan, Hrayr and Ji, Ziwei and Kim, Seungyeon and Schuster, Tal},
  booktitle = {International Conference on Learning Representations (ICLR)},
  year      = {2025}
}

@inproceedings{zhu2025virtual,
  title     = {Beyond Parameters: Exploring Virtual Logic Depth for Scaling Laws},
  author    = {Zhu, Ruike and Zhang, Hanwen and Li, Kevin and Shi, Tianyu and Duan, Yiqun and Wang, Chi and Zhou, Tianyi and Banerjee, Arindam and Qin, Zengyi},
  booktitle = {Advances in Neural Information Processing Systems (NeurIPS)},
  year      = {2026}
}

@inproceedings{geiping2025recurrent,
  title     = {Scaling up Test-Time Compute with Latent Reasoning: A Recurrent Depth Approach},
  author    = {Geiping, Jonas and McLeish, Sean and Jain, Neel and Kirchenbauer, John and Singh, Siddharth and Bartoldson, Brian R. and Kailkhura, Bhavya and Bhatele, Abhinav and Goldstein, Tom},
  booktitle = {Advances in Neural Information Processing Systems (NeurIPS)},
  year      = {2025}
}

@inproceedings{dehghani2018universal,
  title     = {Universal {Transformers}},
  author    = {Dehghani, Mostafa and Gouws, Stephan and Vinyals, Oriol and Uszkoreit, Jakob and Kaiser, {\L}ukasz},
  booktitle = {International Conference on Learning Representations (ICLR)},
  year      = {2019}
}

@article{zhao2026loopquant,
  title   = {{LoopQuant}: Accurate and Efficient Post-Training Quantization for Looped {Transformers}},
  author  = {Zhao, Zhixiong and Xu, Zukang and Hu, Xing and Liu, Lifeng and Sun, Guangyu and Yang, Dawei},
  journal = {arXiv preprint arXiv:2610.16368},
  year    = {2026},
  url     = {https://arxiv.org/abs/2610.16368}
}

@article{li2026loopy,
  title   = {{Loopy}: Low-Bit Quantization Framework for Looped Language Models},
  author  = {Li, Zeyu and Zhang, Yipu and Cheng, Jintao and Li, Xin and Zhang, Wei},
  journal = {arXiv preprint arXiv:2610.05265},
  year    = {2026},
  url     = {https://arxiv.org/abs/2610.05265}
}

@article{li2026feedback,
  title   = {Quantizing Looped {Transformers}: Feedback Exposure and Calibration Blindness},
  author  = {Li, Nux},
  journal = {arXiv preprint arXiv:2609.30820},
  year    = {2026},
  url     = {https://arxiv.org/abs/2609.30820}
}

@article{alimaskina2026extreme,
  title   = {Extreme Low-Bit Inference in Reasoning Models: Failure Modes and Targeted Recovery},
  author  = {Alimaskina, Ekaterina and Rudas, Darya and Shveykin, Denis and Molodtsov, Gleb and Vasiliev, Pavel and Beznosikov, Aleksandr},
  journal = {arXiv preprint arXiv:2606.02011},
  year    = {2026},
  url     = {https://arxiv.org/abs/2606.02011}
}

@article{lian2026inflation,
  title   = {Quantization Inflates Reasoning: Token Inflation as a Hidden Cost of Low-Bit Reasoning Models},
  author  = {Lian, Xinyu and Krichene, Walid and Huang, Beichen and Tanaka, Masahiro and Ruwase, Olatunji and Zhang, Li and Zhang, Minjia},
  journal = {arXiv preprint arXiv:2606.25519},
  year    = {2026},
  url     = {https://arxiv.org/abs/2606.25519}
}

@inproceedings{frantar2022gptq,
  title     = {{GPTQ}: Accurate Post-Training Quantization for Generative Pre-trained {Transformers}},
  author    = {Frantar, Elias and Ashkboos, Saleh and Hoefler, Torsten and Alistarh, Dan},
  booktitle = {International Conference on Learning Representations (ICLR)},
  year      = {2023}
}

@inproceedings{lin2023awq,
  title     = {{AWQ}: Activation-aware Weight Quantization for {LLM} Compression and Acceleration},
  author    = {Lin, Ji and Tang, Jiaming and Tang, Haotian and Yang, Shang and Chen, Wei-Ming and Wang, Wei-Chen and Xiao, Guangxuan and Dang, Xingyu and Gan, Chuang and Han, Song},
  booktitle = {Proceedings of Machine Learning and Systems (MLSys)},
  year      = {2024}
}

@inproceedings{tseng2024quip,
  title     = {{QuIP\#}: Even Better {LLM} Quantization with {Hadamard} Incoherence and Lattice Codebooks},
  author    = {Tseng, Albert and Chee, Jerry and Sun, Qingyao and Kuleshov, Volodymyr and De Sa, Christopher},
  booktitle = {Proceedings of the 41st International Conference on Machine Learning (ICML)},
  year      = {2024}
}

@inproceedings{egiazarian2024aqlm,
  title     = {Extreme Compression of Large Language Models via Additive Quantization},
  author    = {Egiazarian, Vage and Panferov, Andrei and Kuznedelev, Denis and Frantar, Elias and Babenko, Artem and Alistarh, Dan},
  booktitle = {Proceedings of the 41st International Conference on Machine Learning (ICML)},
  year      = {2024}
}

@article{wu2025bitnet,
  title   = {{BitNet} Distillation},
  author  = {Wu, Xun and Huang, Shaohan and Wang, Wenhui and Song, Ting and Dong, Li and Xia, Yan and Wei, Furu},
  journal = {arXiv preprint arXiv:2510.13998},
  year    = {2025},
  url     = {https://arxiv.org/abs/2510.13998}
}

@article{ma2024era,
  title   = {The Era of 1-bit {LLMs}: All Large Language Models are in 1.58 Bits},
  author  = {Ma, Shuming and Wang, Hongyu and Ma, Lingxiao and Wang, Lei and Wang, Wenhui and Huang, Shaohan and Dong, Li and Wang, Ruiping and Xue, Jilong and Wei, Furu},
  journal = {arXiv preprint arXiv:2402.17764},
  year    = {2024},
  url     = {https://arxiv.org/abs/2402.17764}
}

@inproceedings{yu2025dapo,
  title     = {{DAPO}: An Open-Source {LLM} Reinforcement Learning System at Scale},
  author    = {Yu, Qiying and Zhang, Zheng and Zhu, Ruofei and Yuan, Yufeng and Zuo, Xiaochen and Yue, Yu and Dai, Weinan and Fan, Tiantian and Liu, Gaohong and Liu, Lingjun and Liu, Xin and Lin, Haibin and Lin, Zhiqi and Ma, Bole and Sheng, Guangming and Tong, Yuxuan and Zhang, Chi and Zhang, Mofan and Zhang, Wang and Zhu, Hang and Zhu, Jinhua and Chen, Jiaze and Chen, Jiangjie and Wang, Chengyi and Yu, Hongli and Song, Yuxuan and Wei, Xiangpeng and Zhou, Hao and Liu, Jingjing and Ma, Wei-Ying and Zhang, Ya-Qin and Yan, Lin and Qiao, Mu and Wu, Yonghui and Wang, Mingxuan},
  booktitle = {Advances in Neural Information Processing Systems (NeurIPS)},
  year      = {2025}
}

@inproceedings{yang2024gated,
  title     = {Gated {Delta} Networks: Improving {Mamba2} with {Delta} Rule},
  author    = {Yang, Songlin and Kautz, Jan and Hatamizadeh, Ali},
  booktitle = {International Conference on Learning Representations (ICLR)},
  year      = {2025}
}

@article{shao2024deepseekmath,
  title   = {{DeepSeekMath}: Pushing the Limits of Mathematical Reasoning in Open Language Models},
  author  = {Shao, Zhihong and Wang, Peiyi and Zhu, Qihao and Xu, Runxin and Song, Junxiao and Bi, Xiao and Zhang, Haowei and Zhang, Mingchuan and Li, Y. K. and Wu, Y. and Guo, Daya},
  journal = {arXiv preprint arXiv:2402.03300},
  year    = {2024},
  url     = {https://arxiv.org/abs/2402.03300}
}

@inproceedings{hao2024coconut,
  title     = {Training Large Language Models to Reason in a Continuous Latent Space},
  author    = {Hao, Shibo and Sukhbaatar, Sainbayar and Su, DiJia and Li, Xian and Hu, Zhiting and Weston, Jason and Tian, Yuandong},
  booktitle = {Conference on Language Modeling (COLM)},
  year      = {2025}
}

@article{liu2026loopcd,
  title   = {Decoding Looped {Transformers} Better for (Almost) Free},
  author  = {Liu, Weihao and Zheng, Huangjie and Chen, Tianrong and Dilip, Rohit and Bai, Richard He and Jiao, Yizhu and Wang, Yuyang and Zhang, Ruixiang},
  journal = {arXiv preprint arXiv:2610.02185},
  year    = {2026},
  url     = {https://arxiv.org/abs/2610.02185}
}

@inproceedings{agarwal2024gkd,
  title     = {On-Policy Distillation of Language Models: Learning from Self-Generated Mistakes},
  author    = {Agarwal, Rishabh and Vieillard, Nino and Zhou, Yongchao and Stanczyk, Piotr and Ramos, Sabela and Geist, Matthieu and Bachem, Olivier},
  booktitle = {International Conference on Learning Representations (ICLR)},
  year      = {2024}
}

@inproceedings{zheng2024expo,
  title     = {Model Extrapolation Expedites Alignment},
  author    = {Zheng, Chujie and Wang, Ziqi and Ji, Heng and Huang, Minlie and Peng, Nanyun},
  booktitle = {Proceedings of the 63rd Annual Meeting of the Association for Computational Linguistics (ACL)},
  pages     = {1025--1041},
  year      = {2025}
}

@article{cho2026loopspec,
  title   = {{LoopSpec}: Pipelined Self-Speculative Decoding for Looped {Transformers}},
  author  = {Cho, SangLyul and Cui, Langqing and Kim, Sehoon and Han, Dongsu and Han, Insu},
  journal = {arXiv preprint arXiv:2609.17184},
  year    = {2026},
  url     = {https://arxiv.org/abs/2609.17184}
}

@article{liu2026loopahead,
  title   = {{LoopAhead}: Speculating Ahead for Faster Decoding in Looped Language Models},
  author  = {Liu, Zixuan and Xue, Nan and Bao, Rui and Xu, Yuhang and Cao, Xiaofeng and Yao, Jiangchao and Chen, Zhiyong},
  journal = {arXiv preprint arXiv:2610.21594},
  year    = {2026},
  url     = {https://arxiv.org/abs/2610.21594}
}
\bibliographystyle{icml2026}

\newpage
\appendix
\onecolumn
\crefalias{section}{appendix}
\crefalias{subsection}{appendix}
\makeatletter
\def\@sict#1#2#3#4#5#6[#7]#8{\ifnum #2>\c@secnumdepth
    \def\@svsec{}\else
    \refstepcounter{#1}\edef\@svsec{\ifnum#2=1 Appendix~\fi\csname the#1\endcsname}\fi
  \@tempskipa #5\relax
  \ifdim \@tempskipa>\z@
    \begingroup #6\relax
    \@hangfrom{\hskip #3\relax\@svsec.~}{\interlinepenalty \@M #8\par}
    \endgroup
    \csname #1mark\endcsname{#7}\addcontentsline
    {toc}{#1}{\ifnum #2>\c@secnumdepth \else
        \protect\numberline{\csname the#1\endcsname}\fi
      #7}\else
    \def\@svsechd{#6\hskip #3\@svsec #8\csname #1mark\endcsname
      {#7}\addcontentsline
      {toc}{#1}{\ifnum #2>\c@secnumdepth \else
          \protect\numberline{\csname the#1\endcsname}\fi
        #7}}\fi
  \@xsect{#5}}
\makeatother

\section{Distillation and Post-Training Data}
\label{app:data}

\begin{table}[h]
  \caption{Distillation corpus by domain (tokens, millions, and share). Phase 2 is the 32K-token phase used by \method{} (distilled); Phase 1 and the unlooped comparison of \cref{tab:c1} use the general corpus. ``Teacher'' rows are replies of the bf16 Qwen3.5-4B to prompts from the listed sources. Totals are corpus sizes (rows are rounded); phase 1 trains on two epochs of its corpus, phase 2 on $1.17$B tokens, about $0.40$ of an epoch of its corpus.}
  \label{tab:data}
  \vspace{-1em}
  \begin{center}
  \begin{small}
  \begin{tabular}{l l rr rr}
    \toprule
    \textbf{Domain} & \textbf{Source of prompts or text} & \multicolumn{2}{c}{\textbf{Phase 1 (general)}} & \multicolumn{2}{c}{\textbf{Phase 2 (+ code)}} \\
    \midrule
    chat & teacher; UltraChat turns & 416 & 14.2\% & 417 & 14.2\% \\
    math & teacher; GSM8K, MATH, NuminaMath-CoT (train) & 367 & 12.6\% & 379 & 12.9\% \\
    code & teacher; Magicoder OSS-Instruct & 96 & 3.3\% & 96 & 3.3\% \\
    function-level code & teacher; OpenCoder educational, with tests & 141 & 4.8\% & 141 & 4.8\% \\
    tool calls & teacher; glaive, ToolACE, xLAM & 84 & 2.9\% & 84 & 2.9\% \\
    Reasoning Gym & teacher; training task families & 225 & 7.7\% & 225 & 7.7\% \\
    retrieval QA & teacher; HotpotQA (train) & 196 & 6.7\% & 198 & 6.7\% \\
    instruction following & teacher; RLVR-IFEval, Tulu 3 persona & 106 & 3.6\% & 106 & 3.6\% \\
    multiple choice & teacher; MMLU auxiliary train (ARC, OBQA, RACE, ...) & 168 & 5.7\% & 168 & 5.7\% \\
    \textbf{competition code} & teacher; \cref{sec:distill}, passed hidden tests & -- & -- & 200 & 6.8\% \\
    web text & FineWeb & 748 & 25.6\% & 535 & 18.2\% \\
    Wikipedia & WikiText-103 & 124 & 4.2\% & 139 & 4.7\% \\
    conversations & UltraChat & 251 & 8.6\% & 252 & 8.6\% \\
    \midrule
    total & & 2{,}920 & & 2{,}939 & \\
    \bottomrule
  \end{tabular}
  \end{small}
  \end{center}
\end{table}

\paragraph{General distillation data.}
\Cref{tab:data} lists the 12 domains. The teacher-generated domains (62\% of tokens) are replies of the bf16 model to prompts from public training sets, 30--70\% of them with thinking depending on the domain; the remaining domains are raw web text, Wikipedia and UltraChat conversations. Every prompt that shares a 13-word passage with a benchmark question is removed. Phase 1 runs two epochs of 8K-token blocks ($5.84$B tokens, $89{,}124$ steps at batch 8 under warmup-stable-decay); phase 2 branches from the pre-decay checkpoint at step $66{,}843$ and runs $4{,}456$ cosine-decayed steps ($1.17$B tokens) on 32K-token whole-document blocks with $\tau(t)$ held at its $0.05$ floor.

\paragraph{Competition-format code data.}
\label{app:codedata}
Before this data was added, no code reply in the corpus read standard input, and half of the code rows were answers without thinking, while LiveCodeBench is scored in thinking mode.
The problems are the training splits of code\_contests (4{,}942 problems), TACO (2{,}796) and APPS (1{,}726): $9{,}464$ problems in standard-input or starter-code format, each with hidden tests validated against a reference solution; 701 further problems are held out for monitoring.
Each problem is sampled four times, each time in one of three wordings: LiveCodeBench's own prompt format (40\%), a plain statement with a one-line instruction (30\%), or a reworded instruction that shows the starter code plainly (30\%).
The teacher answers with thinking on, at the model card's sampling settings ($T{=}0.6$, top-$p$ $0.95$, top-$k$ $20$) and a 28{,}672-token cap.
A sandbox runs each final program against the problem's hidden tests, and a trace is kept only if it passes all of them; $16{,}910$ of $36{,}412$ replies do ($46.4\%$), at the same rate for the three wordings.
Beyond a 13-word and paraphrase check against LiveCodeBench v6, HumanEval+, MBPP+ and the other benchmarks, we drop 353 problems that are near copies of the held-out ones and 8 whose sample inputs match LiveCodeBench's, and we cluster 2{,}289 near-duplicates inside the pool; no paraphrase of a LiveCodeBench v6 problem was found.
We keep at most two traces per problem or cluster, preferring short traces and one trace per wording, which leaves $8{,}692$ traces from $4{,}743$ problems and 99.8M tokens (mean reply about 12K tokens, 90th percentile about 21K).
Each trace is placed whole in a 32K-token block and the set is repeated twice, so that it makes up $6.8\%$ of the second phase; web text shrinks from $25.6\%$ to $18.2\%$ and the total number of tokens stays the same.

\begin{table}[h]
  \caption{Post-training prompt pools (after decontamination) and prompts per step.}
  \label{tab:rlpool}
  \vspace{-1em}
  \begin{center}
  \begin{small}
  \resizebox{\textwidth}{!}{%
  \begin{tabular}{l l r r l}
    \toprule
    \textbf{Domain} & \textbf{Source} & \textbf{Pool} & \textbf{Per step} & \textbf{Reward} \\
    \midrule
    math & MATH train L3--5; NuminaMath (olympiad, AMC/AIME, AoPS, K-12) & 2{,}715 & 12 & boxed answer, symbolic check \\
    competition code & code\_contests, TACO, APPS (train) & 9{,}464 & 7 & fraction of hidden tests \\
    function-level code & OpenCoder educational & 89{,}898 & 3 & fraction of hidden asserts \\
    instruction following & 1--5 IFEval-style constraints & 3{,}000 & 4 & all constraints, strict \\
    multiple choice & ARC-Challenge/Easy, OpenBookQA, SciQ & 3{,}000 & 3 & answer letter \\
    chat & UltraChat first turns & 3{,}000 & 3 & none (distillation only) \\
    \bottomrule
  \end{tabular}}
  \end{small}
  \end{center}
\end{table}

\paragraph{Held-out competition slice.} A 5-gram check after training found that 100 of the 300 held-out competition problems used for checkpoint selection have a near copy in the RL competition pool (Jaccard $\ge 0.5$ or containment $\ge 0.7$). On the 200 clean problems the step-75 gain is $+6.0$ ($[-0.5, +12.0]$), the same as on the near copies; all reported benchmarks are decontaminated against every training pool.

\section{Depth Table}
\label{app:depth}

\begin{table}[h]
  \caption{\method{} (distilled) and \method{} + RL (step 75) at each loop count, decoded plainly ($\omega{=}0$) and with LoopCD ($\omega{=}1$). $\Delta$: \method{} + RL minus the distilled model at the same $R$ and $\omega$, computed before rounding; $\blacktriangle$: 95\% paired bootstrap interval excludes 0. At $R{=}1$ both models run the same bit-identical pass-0 weights; the two scores come from independent sampling runs on different GPU types, and their difference is sampling noise.}
  \label{tab:depth}
  \vspace{-1em}
  \begin{center}
  \begin{small}
  \resizebox{\textwidth}{!}{%
  \begin{tabular}{c c c rrl rrl rrl rrl}
    \toprule
     & & & \multicolumn{3}{c}{\textbf{Thinking core}} & \multicolumn{3}{c}{\textbf{AIME 25/26}} & \multicolumn{3}{c}{\textbf{Non-thinking core}} & \multicolumn{3}{c}{\textbf{Agentic \& reasoning}} \\
    $R$ & \textbf{Passes} & $\omega$ & distilled & + RL & $\Delta$ & distilled & + RL & $\Delta$ & distilled & + RL & $\Delta$ & distilled & + RL & $\Delta$ \\
    \midrule
    1 & 32 & 0 & 76.6 & 77.3 & $+0.7$ & 20.0 & 22.1 & $+2.1$ & 73.1 & 73.0 & $0.0$ & 40.9 & 41.6 & $+0.7$ \\
    2 & 52 & 0 & 79.5 & 81.1 & $+1.6\blacktriangle$ & 26.7 & 29.2 & $+2.5$ & 75.2 & 76.9 & $+1.6\blacktriangle$ & 44.1 & 45.9 & $+1.8$ \\
    2 & 52 & 1 & 79.3 & 81.4 & $+2.1\blacktriangle$ & 25.8 & 32.7 & $+6.9\blacktriangle$ & 75.3 & 77.2 & $+1.9\blacktriangle$ & 45.9 & 48.9 & $+3.1\blacktriangle$ \\
    3 & 72 & 0 & 80.0 & 81.7 & $+1.7\blacktriangle$ & 27.1 & 31.2 & $+4.2\blacktriangle$ & 75.5 & 76.8 & $+1.3\blacktriangle$ & 43.7 & 46.5 & $+2.8\blacktriangle$ \\
    3 & 72 & 1 & 78.8 & \textbf{82.1} & $+3.3\blacktriangle$ & 24.8 & \textbf{33.5} & $+8.7\blacktriangle$ & 75.3 & 78.6 & $+3.3\blacktriangle$ & 45.9 & \textbf{50.7} & $+4.8\blacktriangle$ \\
    4 & 92 & 0 & 80.0 & 81.8 & $+1.8\blacktriangle$ & 29.0 & 33.1 & $+4.2\blacktriangle$ & 75.3 & 77.1 & $+1.8\blacktriangle$ & 44.8 & 47.8 & $+3.0\blacktriangle$ \\
    4 & 92 & 1 & 79.7 & 81.8 & $+2.2\blacktriangle$ & 25.4 & 32.3 & $+6.9\blacktriangle$ & 75.4 & \textbf{79.2} & $+3.8\blacktriangle$ & 45.8 & 50.4 & $+4.6\blacktriangle$ \\
    \bottomrule
  \end{tabular}%
  }
  \end{small}
  \end{center}
\end{table}

\paragraph{Paired comparisons behind \cref{sec:c3,sec:c4,sec:c5}.}
The two $R{=}1$ rows run bit-identical weights in two sampling runs on different GPU types; their difference ($+0.7$ core, $+2.1$ AIME) is not significant.
On the same RL weights at $R{=}3$, $\omega{=}1$ minus $\omega{=}0$ is $+0.4$ $[-0.5, +1.3]$ on the thinking core, $+2.3$ $[-1.2, +6.2]$ on AIME, $+4.2$ $[+2.0, +6.4]$ on agentic \& reasoning and $+1.8$ $[+0.8, +2.8]$ on the non-thinking core.
At $\omega{=}1$, $R{=}3$ minus $R{=}2$ is $+0.7$ $[-0.3, +1.5]$ core, $+0.8$ $[-2.7, +4.8]$ AIME, $+1.3$ $[+0.4, +2.3]$ non-thinking core and $-4.0$ $[-7.4, -0.6]$ on LiveCodeBench.
The lead of $R{=}3$ over $R{=}1$ is $3.4$ core and $7.1$ AIME points before RL and $+4.8$ $[+3.7, +5.8]$ and $+11.5$ $[+5.8, +17.5]$ after RL at $\omega{=}1$; its change, paired over problems, is $+1.4$ $[+0.1, +2.7]$ on the thinking core, $+4.4$ $[-0.2, +9.6]$ on AIME, $+6.2$ $[+3.3, +9.0]$ on agentic \& reasoning and $+3.1$ $[+1.8, +4.4]$ on the non-thinking core.
Against the unlooped model, \method{} + RL ($R{=}3$, $\omega{=}1$) leads by $+4.2$ $[+3.1, +5.2]$ core and $+10.8$ $[+5.0, +17.1]$ AIME; this comparison also includes the phase-2 code data and RL, which the unlooped model did not get.

\section{LoopCD Before RL}
\label{app:cdbefore}

\Cref{tab:cdbefore} decodes \method{} (distilled) with LoopCD at $\omega{=}1$ and compares it with plain decoding on the same weights at $R{=}3$.
Extrapolation does not help before RL: the thinking core falls by $1.2$ points (significant) and AIME by $2.3$; only BFCL improves significantly among single benchmarks, and the agentic \& reasoning average barely so.
On held-out math, $\omega{=}1.5$ costs $6.0$ points, and the same pattern holds at $R{=}2$ and $R{=}4$ (\cref{tab:depth}).
After loop-only RL, the same decoding improves every average (\cref{tab:c3}, \cref{sec:c4}).

\begin{table}[h]
  \caption{LoopCD before RL: \method{} (distilled) at $R{=}3$, plain ($\omega{=}0$) vs.\ LoopCD ($\omega{=}1$) decoding of the same weights. $\Delta$: paired 95\% bootstrap CI, computed before rounding; $\blacktriangle$/$\blacktriangledown$: CI excludes 0.}
  \label{tab:cdbefore}
  \vspace{-1em}
  \begin{center}
  \begin{small}
  \begin{tabular}{l r r l}
    \toprule
    \textbf{Benchmark} & \textbf{$\omega{=}0$} & \textbf{$\omega{=}1$} & \textbf{$\Delta$} \\
    \midrule
    \multicolumn{4}{l}{\textit{Thinking}} \\
    MMLU-Redux & 76.4 & 76.0 & $-0.3$ [$-1.3$, $+0.6$] \\
    GSM8K & 94.8 & 93.7 & $-1.1$ [$-2.3$, $+0.1$] \\
    MATH-500 ($\times4$) & 83.2 & 81.5 & $-1.7$ [$-3.4$, $0.0$] \\
    HumanEval+ ($\times4$) & 74.1 & 72.6 & $-1.5$ [$-4.7$, $+1.7$] \\
    MBPP+ ($\times4$) & 78.5 & 77.0 & $-1.5$ [$-3.5$, $+0.6$] \\
    IFEval & 73.0 & 71.9 & $-1.1$ [$-5.0$, $+2.8$] \\
    \textbf{Thinking core (6)} & \textbf{80.0} & \textbf{78.8} & $\bm{-1.2}$ [$-2.2$, $-0.2$] $\blacktriangledown$ \\
    \addlinespace[3pt]
    AIME 2025 ($\times8$) & 25.0 & 25.4 & $+0.4$ [$-3.3$, $+4.2$] \\
    AIME 2026 ($\times8$) & 29.2 & 24.2 & $-5.0$ [$-10.8$, $0.0$] \\
    \textbf{AIME 25/26} & \textbf{27.1} & \textbf{24.8} & $\bm{-2.3}$ [$-5.6$, $+0.8$] \\
    LiveCodeBench v6 & 24.0 & 23.4 & $-0.6$ [$-5.1$, $+4.0$] \\
    \addlinespace[3pt]
    BFCL v3 & 55.7 & 57.2 & $+1.5$ [$+0.2$, $+2.8$] $\blacktriangle$ \\
    IFBench & 33.3 & 35.3 & $+2.0$ [$-3.3$, $+7.3$] \\
    MuSR & 61.9 & 63.6 & $+1.7$ [$-1.2$, $+4.6$] \\
    $\tau^2$-bench & 23.7 & 27.3 & $+3.6$ [$-2.5$, $+10.1$] \\
    \textbf{Agentic \& reasoning (4)} & \textbf{43.7} & \textbf{45.9} & $\bm{+2.2}$ [$+0.02$, $+4.4$] $\blacktriangle$ \\
    \midrule
    \multicolumn{4}{l}{\textit{Non-thinking}} \\
    MMLU-Redux & 74.5 & 74.7 & $+0.2$ [$-0.9$, $+1.2$] \\
    GSM8K & 87.9 & 89.2 & $+1.3$ [$-0.3$, $+2.9$] \\
    MATH-500 & 83.6 & 82.6 & $-1.0$ [$-4.6$, $+2.6$] \\
    HumanEval+ ($\times4$) & 63.0 & 64.9 & $+2.0$ [$-0.9$, $+4.9$] \\
    MBPP+ ($\times4$) & 72.7 & 71.5 & $-1.2$ [$-3.1$, $+0.7$] \\
    IFEval & 71.2 & 68.8 & $-2.4$ [$-5.7$, $+0.7$] \\
    \textbf{Non-thinking core (6)} & \textbf{75.5} & \textbf{75.3} & $\bm{-0.2}$ [$-1.2$, $+0.9$] \\
    \bottomrule
  \end{tabular}
  \end{small}
  \end{center}
\end{table}

\section{Splitting the LoopCD Shift After RL}
\label{app:loopsplit}

Loop-only RL leaves pass 0, the unlooped layers and the embedding bit-identical (all $738$ shared tensors of the distilled and RL checkpoints are equal at steps 75 and 125).
We build one checkpoint that, in every period, runs the shared pass 0 and then both refinement branches from the same $\bm{s}_0$: the RL checkpoint's passes ($\bm{s}_{\text{RL}}$) and the distilled model's ($\bm{s}_{\text{dist}}$).
The period output is then $\bm{s}_{\text{RL}} + \omega(\bm{s}_{\text{RL}} - \bm{s}_0)$ (LoopCD), $\bm{s}_{\text{RL}} + \omega(\bm{s}_{\text{RL}} - \bm{s}_{\text{dist}})$ (RL update only) or $\bm{s}_{\text{RL}} + \omega(\bm{s}_{\text{dist}} - \bm{s}_0)$ (distilled shift only); the first is the sum of the other two minus $\bm{s}_{\text{RL}}$.
In greedy decoding the combined checkpoint reproduces the plain RL checkpoint, the plain distilled model and LoopCD on the RL checkpoint within bf16 noise.

\paragraph{Teacher KL, hidden states and reply length.} On held-out distillation text at $R{=}3$, LoopCD at $\omega{=}1$ raises the per-token teacher KL of step 75 by $8.2\%$ over $\omega{=}0$ ($17.7\%$ on math, $11.8\%$ on code), against $2.3\%$ for the distilled model; the unguided checkpoint stays within $+0.9\%$ of the distilled model. In both models each refinement pass moves the period-end state slightly away from the teacher's state at that layer (relative distance $0.614 \to 0.621 \to 0.625$ in the first period), and the extrapolated state stays within the per-channel range the next period and the late layers see without guidance (cosine to the unguided state $\ge 0.98$). On LiveCodeBench, $\omega{=}1$ lengthens step 75's replies from $54.4$K to $61.5$K tokens ($61\% \to 73\%$ at the $81{,}920$-token budget; distilled model $48.4$K, $52\%$).

During RL, on identical prompts, $\omega{=}1$ math rollouts climb from $2$ points below $\omega{=}0$ (steps 0--39) to $7$--$12$ points above (steps 70--149), while $\omega{=}1.5$ stops hurting; held-out math $\omega{=}1$ minus $\omega{=}0$ grows from $+0.1$ (step 25) to $+3.3$ and $+3.4$ (steps 75 and 100, both significant; \tianchi{\cref{fig:loopsplit}a}).

\paragraph{Splitting the shift.}
\Cref{tab:loopsplit} scores each decoding on a held-out check (AIME 2022--24, $90 \times 2$ replies at a 32K budget; MATH Levels 4--5, 300 problems at 32K; MBPP train and validation, 394 problems at 81{,}920 tokens; temperature $0.6$, presence penalty $1.5$), which differs from the benchmarks of \cref{sec:eval}.

\begin{table}[h]
  \caption{The LoopCD shift split into the distilled loop's shift and the RL update ($R{=}3$, $\omega{=}1$), and lower sampling temperatures, on the held-out check. Differences are paired against the plain RL checkpoint over problems, seeds pooled (95\% bootstrap interval, 4{,}000 resamples; $\blacktriangle$/$\blacktriangledown$: interval excludes 0).}
  \label{tab:loopsplit}
  \vspace{-1em}
  \begin{center}
  \begin{small}
  \begin{tabular}{l l l l l}
    \toprule
    \textbf{Checkpoint} & \textbf{Decoding} & \textbf{AIME 2022--24} & \textbf{MATH L4--5} & \textbf{MBPP} \\
    \midrule
    step 75 (4 seeds) & plain (score) & 28.4 & 68.4 & 63.6 \\
     & LoopCD & $+2.2$ [$-1.3$, $+5.9$] & $+2.3$ [$+0.3$, $+4.2$] $\blacktriangle$ & $-0.2$ [$-2.4$, $+2.0$] \\
     & RL update only & $+1.9$ [$-2.2$, $+5.9$] & $+2.6$ [$+0.4$, $+4.9$] $\blacktriangle$ & $+1.4$ [$-0.7$, $+3.5$] \\
     & distilled shift only & $-4.0$ [$-8.5$, $+0.1$] & $+0.6$ [$-1.5$, $+2.7$] & $-2.1$ [$-4.3$, $0.0$] \\
    \midrule
    step 125 (2 seeds) & plain (score) & 33.0 & 67.3 & 60.2 \\
     & LoopCD & $-1.4$ [$-6.0$, $+2.9$] & $+5.1$ [$+1.7$, $+8.2$] $\blacktriangle$ & $+4.6$ [$+1.8$, $+7.4$] $\blacktriangle$ \\
     & RL update only & $-1.7$ [$-6.0$, $+2.6$] & $+5.9$ [$+2.9$, $+8.9$] $\blacktriangle$ & $+4.6$ [$+1.9$, $+7.1$] $\blacktriangle$ \\
     & distilled shift only & $-6.6$ [$-12.1$, $-1.7$] $\blacktriangledown$ & $+2.0$ [$-0.8$, $+4.9$] & $+1.6$ [$-1.3$, $+4.6$] \\
    \midrule
    step 75 (2 seeds) & plain, $T{=}0.5$ & $-1.4$ [$-6.0$, $+2.9$] & $+1.3$ [$-1.7$, $+4.4$] & $0.0$ [$-3.0$, $+2.9$] \\
     & plain, $T{=}0.4$ & $-6.9$ [$-11.8$, $-2.3$] $\blacktriangledown$ & $-2.0$ [$-4.9$, $+0.7$] & $+0.4$ [$-2.8$, $+3.4$] \\
    \bottomrule
  \end{tabular}
  \end{small}
  \end{center}
\end{table}

\section{Looped vs.\ Unlooped: Paired Differences}
\label{app:c1}

\begin{table}[ht]
  \caption{\method{} ($R{=}3$) vs.\ the unlooped ternary model, both distilled on the general data, with 6-bit and 4-bit embeddings, and bf16 Qwen3.5-4B for reference. The last two columns are paired differences against the unlooped model with \texttt{e6} (95\% bootstrap intervals over problems, computed before rounding; $\blacktriangle$/$\blacktriangledown$: interval excludes 0). Decode tokens/s on one H100 at batch 1.}
  \label{tab:c1}
  \vspace{-1em}
  \begin{center}
  \begin{small}
  \resizebox{\textwidth}{!}{%
  \begin{tabular}{l r rr rr rl rl}
    \toprule
     & \textbf{bf16} & \multicolumn{2}{c}{\textbf{Ternary, no loop}} & \multicolumn{2}{c}{\textbf{\method{}}} & \multicolumn{2}{c}{\textbf{\method{} e6 $-$ no loop e6}} & \multicolumn{2}{c}{\textbf{\method{} e4 $-$ no loop e6}} \\
     & & \texttt{e6} & \texttt{e4} & \texttt{e6} & \texttt{e4} & & & & \\
    \midrule
    Size (GB) & 8.41 & 1.304 & 1.145 & 1.420 & 1.261 & & & & \\
    Decode tokens/s & -- & 229 & -- & 98 & -- & & & & \\
    \midrule
    \multicolumn{10}{l}{\textit{Thinking}} \\
    MMLU-Redux & 88.8 & 75.7 & 75.7 & 76.4 & 76.6 & $+0.7$ & [$-0.4$, $+1.8$] & $+0.9$ & [$-0.2$, $+1.9$] \\
    GSM8K & 96.1 & 92.1 & 92.6 & 93.4 & 93.8 & $+1.3$ & [$-0.2$, $+2.7$] & $+1.7$ & [$+0.3$, $+3.0$] $\blacktriangle$ \\
    MATH-500 ($\times4$) & 98.1 & 80.5 & 79.1 & 84.0 & 83.4 & $+3.6$ & [$+1.8$, $+5.4$] $\blacktriangle$ & $+2.9$ & [$+1.1$, $+4.8$] $\blacktriangle$ \\
    HumanEval+ ($\times4$) & 88.7 & 70.3 & 71.5 & 72.1 & 72.9 & $+1.8$ & [$-2.0$, $+5.8$] & $+2.6$ & [$-1.2$, $+6.4$] \\
    MBPP+ ($\times4$) & 87.6 & 76.2 & 74.7 & 76.7 & 75.8 & $+0.5$ & [$-1.8$, $+2.8$] & $-0.4$ & [$-2.6$, $+1.8$] \\
    IFEval & 83.5 & 72.6 & 71.9 & 76.0 & 74.3 & $+3.3$ & [$-0.7$, $+7.4$] & $+1.7$ & [$-2.0$, $+5.4$] \\
    \textbf{Thinking core (6)} & \textbf{90.5} & \textbf{77.9} & \textbf{77.6} & \textbf{79.8} & \textbf{79.5} & $\bm{+1.9}$ & [$+0.8$, $+3.0$] $\blacktriangle$ & $\bm{+1.6}$ & [$+0.5$, $+2.6$] $\blacktriangle$ \\
    \addlinespace[3pt]
    AIME 2025 ($\times8$) & 74.6 & 24.6 & 22.1 & 26.7 & 27.5 & $+2.1$ & [$-3.3$, $+8.3$] & $+2.9$ & [$-1.2$, $+7.5$] \\
    AIME 2026 ($\times8$) & 79.6 & 20.8 & 18.8 & 26.2 & 30.0 & $+5.4$ & [$+2.1$, $+9.2$] $\blacktriangle$ & $+9.2$ & [$+2.9$, $+15.8$] $\blacktriangle$ \\
    \textbf{AIME 25/26} & \textbf{77.1} & \textbf{22.7} & \textbf{20.4} & \textbf{26.5} & \textbf{28.8} & $\bm{+3.8}$ & [$+0.4$, $+7.3$] $\blacktriangle$ & $\bm{+6.0}$ & [$+2.3$, $+10.0$] $\blacktriangle$ \\
    LiveCodeBench v6 & 54.3 & 15.4 & 16.6 & 19.4 & 13.7 & $+4.0$ & [$0.0$, $+8.6$] & $-1.7$ & [$-6.3$, $+2.9$] \\
    \addlinespace[3pt]
    BFCL v3 & 65.8 & 55.7 & 55.9 & 57.0 & 56.5 & $+1.3$ & [$-0.1$, $+2.6$] & $+0.8$ & [$-0.5$, $+2.2$] \\
    IFBench & 53.7 & 34.3 & 29.7 & 35.0 & 35.7 & $+0.7$ & [$-4.0$, $+5.3$] & $+1.3$ & [$-3.7$, $+6.3$] \\
    MuSR & 62.8 & 62.2 & 63.1 & 62.8 & 61.6 & $+0.7$ & [$-2.5$, $+3.8$] & $-0.5$ & [$-4.1$, $+3.0$] \\
    $\tau^2$-bench & 77.3 & 19.1 & 16.6 & 23.7 & 20.5 & $+4.7$ & [$-1.1$, $+10.4$] & $+1.4$ & [$-4.0$, $+6.5$] \\
    \textbf{Agentic \& reasoning (4)} & \textbf{64.9} & \textbf{42.8} & \textbf{41.3} & \textbf{44.6} & \textbf{43.6} & $\bm{+1.8}$ & [$-0.2$, $+3.9$] & $\bm{+0.8}$ & [$-1.2$, $+2.7$] \\
    \midrule
    \multicolumn{10}{l}{\textit{Non-thinking}} \\
    MMLU-Redux & 87.8 & 73.2 & 73.1 & 75.1 & 74.6 & $+1.9$ & [$+0.7$, $+3.0$] $\blacktriangle$ & $+1.4$ & [$+0.2$, $+2.4$] $\blacktriangle$ \\
    GSM8K & 92.7 & 87.6 & 87.5 & 87.8 & 88.4 & $+0.2$ & [$-1.6$, $+2.1$] & $+0.8$ & [$-1.0$, $+2.7$] \\
    MATH-500 & 96.2 & 76.2 & 77.2 & 79.4 & 81.0 & $+3.2$ & [$-0.4$, $+6.6$] & $+4.8$ & [$+1.6$, $+8.2$] $\blacktriangle$ \\
    HumanEval+ ($\times4$) & 76.1 & 61.7 & 60.2 & 65.5 & 63.7 & $+3.8$ & [$0.0$, $+7.8$] & $+2.0$ & [$-2.0$, $+5.9$] \\
    MBPP+ ($\times4$) & 83.1 & 71.5 & 70.8 & 71.5 & 70.9 & $0.0$ & [$-2.5$, $+2.5$] & $-0.6$ & [$-3.2$, $+2.1$] \\
    IFEval & 82.4 & 70.8 & 68.4 & 71.4 & 71.0 & $+0.6$ & [$-3.1$, $+4.3$] & $+0.2$ & [$-3.7$, $+4.1$] \\
    \textbf{Non-thinking core (6)} & \textbf{86.4} & \textbf{73.5} & \textbf{72.9} & \textbf{75.1} & \textbf{74.9} & $\bm{+1.6}$ & [$+0.4$, $+2.8$] $\blacktriangle$ & $\bm{+1.4}$ & [$+0.2$, $+2.7$] $\blacktriangle$ \\
    \bottomrule
  \end{tabular}%
  }
  \end{small}
  \end{center}
\end{table}

Phase-2 competition code (\method{} (distilled) minus \method{} on the general data, both $R{=}3$, \texttt{e6}) raises LiveCodeBench by $+4.6$ $[+0.6, +9.1]$ and moves the thinking core by $+0.2$, AIME by $+0.6$, agentic \& reasoning by $-1.0$ and the non-thinking core by $+0.4$, none significantly. With a 4-bit embedding, \method{} loses $5.7$ $[-9.7, -1.7]$ points on LiveCodeBench, its only significant change.

\section{Ablations of the Loop Design}
\label{app:ablations}

\begin{table}[h]
  \caption{Loop designs on the ternary 4B model (general data): validation KL at the end of phase 1 (32 blocks of 8K tokens), mean raw gate parameters $\gamma_2/\gamma_3$ of passes 2--3 (initialized at $0.125/0.0625$; $^{\dagger}$\,under \method{}'s softplus floor $f_r = (0.0625, 0.03125)$, the effective gate scales are $\tilde\gamma_2/\tilde\gamma_3 = 0.063/0.031$, whereas the two ablations omit the floor so $\tilde\gamma_r = \gamma_r$), and the thinking core after phase 2 at the best $R$ (earlier protocol: single sample per problem, uniform 81{,}920-token budget; not comparable with \cref{tab:c1}). The unlooped model used global batch 6 and a 20\% decay; the shared-bank and w/o-progressive runs used phase-1 $R$ weights $(0.20, 0.35, 0.25, 0.20)$ vs.\ $(0.15, 0.25, 0.30, 0.30)$ for \method{}, which branched from the w/o-progressive run at step $14{,}000$.}
  \label{tab:lineage}
  \vspace{-1em}
  \begin{center}
  \begin{small}
  \begin{tabular}{l cccc c c}
    \toprule
    \textbf{Model} & $R{=}1$ & $R{=}2$ & $R{=}3$ & $R{=}4$ & $\gamma_2/\gamma_3$ & \textbf{Core (best $R$)} \\
    \midrule
    Ternary, no loop & 0.1139 & -- & -- & -- & -- & 77.7 \\
    Loop with one shared refinement bank & 0.1189 & 0.1117 & 0.1117 & 0.1117 & ${\approx}0$ / ${\approx}0$ & 80.3 \\
    \method{} w/o progressive loss & 0.1163 & \textbf{0.1094} & 0.1094 & 0.1093 & 0.014 / 0.001 & \textbf{81.3} \\
    \method{} & 0.1177 & 0.1109 & 0.1104 & 0.1103 & 0.046 / 0.025$^{\dagger}$ & 79.8 \\
    \bottomrule
  \end{tabular}
  \end{small}
  \end{center}
\end{table}

With one refinement bank shared by passes 1--3 (one copy of the scales and skip), passes 2 and 3 switch off and $R{=}2$, $3$ and $4$ give the same KL.
Recursive per-pass weights beat the shared bank at every depth, but their deep gates still close.
The progressive hinge and gate floor keep them open ($R{=}4 < R{=}3 < R{=}2$ in KL) at a cost of about $1.5\%$ in KL at the best depth and of distilled accuracy: without them the model reaches a higher thinking core ($81.3$ vs.\ $79.8$; on MATH-500 with four samples, $+2.4$ $[+0.9, +4.0]$ at $R{=}3$). The two runs differ in three ways at once (the hinge, the floor and the phase-1 $R$ weights), and we kept the full objective for its open deep gates without testing the final RL recipe from the model trained without them.
Adapters on the residual stream for passes 2--3 (not shown) made $R{=}3$ and $R{=}4$ worse than $R{=}2$ and were dropped.
Earlier 2{,}000-step probes on the binary core showed that tying weights across different layers raises KL by $51\%$, that a 20-layer corridor loop with first-pass layer supervision gains nothing over no loop, and that period-local loops with period-end supervision gain $14\%$ against a 2-bit baseline.

\section{Binary Core: 1-Bit Looped Model and Loop-Only RL}
\label{app:binary}

The same construction with LittleBit's binary Dual-SVID factorization \citep{lee2025littlebit} as the core ($2.73$\,bpw on the linear layers, one refinement bank shared by passes $1$--$3$, the multi-depth loss without the progressive hinge) gives \method{}-Binary at $1.781$\,GB; the unlooped binary model takes $1.735$\,GB.
These runs were evaluated under an earlier protocol with a uniform 81{,}920-token budget: single-sample core and MATH-500, 4 unseeded samples on MATH $\times4$, and 8 AIME requests that all carried the same seed, which yields only about 3 distinct replies per problem, so the AIME numbers here rest on fewer independent samples than their count suggests and are not comparable with the main-text tables.

\begin{table}[h]
  \caption{Binary core, thinking mode. MATH $\times4$: 4 samples per problem, paired difference against the unlooped model; AIME: 8 seeded replies.}
  \label{tab:binary}
  \vspace{-1em}
  \begin{center}
  \begin{small}
  \begin{tabular}{l r rrrr}
    \toprule
    \textbf{Model} & \textbf{GB} & \textbf{Core} & \textbf{MATH-500} & \textbf{MATH $\times4$ vs.\ no loop} & \textbf{AIME 25/26} \\
    \midrule
    Binary, no loop & 1.735 & 69.9 & 62.4 & (64.7) & 3.8 / 7.1 \\
    \method{}-Binary, $R{=}1$ & 1.781 & 68.0 & 59.0 & $-5.2$ [$-7.1$, $-3.2$] $\blacktriangledown$ & -- \\
    \method{}-Binary, $R{=}2$ & 1.781 & 72.9 & 72.0 & $+4.6$ [$+2.8$, $+6.3$] $\blacktriangle$ & -- \\
    \method{}-Binary, $R{=}3$ & 1.781 & 74.4 & 72.4 & -- & 15.4 / 13.8 \\
    \method{}-Binary + RL, $R{=}3$ & 1.781 & 77.4 & 81.4 & -- & 21.2 / 22.5 \\
    \bottomrule
  \end{tabular}
  \end{small}
  \end{center}
\end{table}

Looping gives $+4.6$ on MATH-500 over the unlooped model at $R{=}2$ and $+9.2$ on pooled AIME at $R{=}3$, while the one-pass model is worse than the unlooped one ($-5.2$): the shared weights are tuned for the looped path.
Math-only loop-only GRPO (200 steps, 23.3M parameters, 16K cap, difficulty-routed loop count) then raises MATH-500 by $+9.0$ (63 problems wrong to right, 18 right to wrong), pooled AIME by $+7.3$, the thinking core from 74.4 to 77.4 and the non-thinking core from 68.0 to 68.7, with teacher KL $+2.6\%$ and the one-pass model unchanged.
The gain is not depth-specific: on held-out MATH Levels 4--5, the RL gain at $R{=}3$ minus that at $R{=}2$ is $+1.0$ and not significant, as expected when every refinement pass reads one shared bank.
We did not run the same RL on the unlooped model, so we claim only that loop-only RL improves the looped model at no size cost, not that loops are why RL works.

\section{Earlier Post-Training Runs}
\label{app:arms}

All runs below train only the loop parameters of the ternary looped model.

Math-only GRPO with a 16K cap, in which capped replies count as wrong, ran for 200 steps at LR $10^{-4}$ on \method{} w/o progressive loss. Under the current protocol it gained $4.2$ points on MATH-500 and $4.3$ on IFEval (\cref{tab:length}) but lost $6.5$ points of pooled AIME (AIME 2025/26 $-7.1$/$-5.8$; $-10.8$ under the earlier fixed-seed protocol), its single-sample thinking core rose from $81.3$ to $82.9$ under the earlier protocol, and its teacher KL rose by $7.2\%$, above our $5\%$ limit. The deep gates stayed closed and the gain was not specific to depth. Resumed from step 50 with a 24K cap, the same run kept most of its AIME score at step 100 (AIME 2025/26 at 32.9/30.0, against 28.7/21.7 at 16K).

Multi-domain RL with a 32K cap, in which capped replies get no advantage, was run on both looped variants. It improved code, but at step 50 lost $4.5$ points of thinking-mode MATH-500, $9.4$ of IFEval and $7.0$ of IFBench, all in problems whose replies newly reached the budget (\cref{app:length}). On \method{}, about 60\% of its competition-code groups were entirely wrong, which led to the data of \cref{sec:distill}.

Mixing loop counts $R \in \{2,3,4\}$ within a group, with a 20$\times$ learning rate on the gates, gave no depth-specific credit: training accuracy at $R{=}2$, 3 and 4 stayed equal and the deep gates fell onto their floors.
A final variant weighted the credit of tokens by how much the loops changed them and anchored a logit-level form of LoopCD to the teacher; at step 25 it lost $0.5$ points of thinking core and $5.5$ of IFEval while gaining $1.9$ on the non-thinking core, and its replies still grew.

\section{What We Learned About Reply Length}
\label{app:length}

\begin{table}[h]
  \caption{Changes after earlier RL runs, split by problem class (thinking mode, points). A problem is \emph{capped} under a model when most of its replies reach the budget. Every problem falls into one of four classes (both finish, newly capped, newly finish, both capped) whose contributions add up to the difference; the table shows the two largest, so the shown columns need not sum to it.}
  \label{tab:length}
  \vspace{-1em}
  \begin{center}
  \begin{small}
  \begin{tabular}{ll r r r r}
    \toprule
    \textbf{Run} & \textbf{Benchmark} & \textbf{Difference} & \textbf{Capped share} & \textbf{Changed class} & \textbf{Both finish} \\
    \midrule
    multi-domain, 32K & MATH-500 & $-4.5\blacktriangledown$ & $11 \to 18\%$ & $-3.9$ (newly capped) & $-0.8$ \\
     & IFEval & $-9.4\blacktriangledown$ & $12 \to 23\%$ & $-12.4$ (newly capped) & $-0.4$ \\
     & MBPP+ & $+5.0\blacktriangle$ & $0.5 \to 1.6\%$ & -- & $+5.0$ \\
    math only, 16K & MATH-500 & $+4.2\blacktriangle$ & $12 \to 0.2\%$ & $+6.0$ (newly finish) & $-1.8$ \\
     & IFEval & $+4.3\blacktriangle$ & $12 \to 4\%$ & $+8.3$ (newly finish) & $-2.0$ \\
     & AIME 25 & $-7.1\blacktriangledown$ & $46 \to 2\%$ & $-0.4$ (newly finish) & $-6.7$ \\
    \bottomrule
  \end{tabular}
  \end{small}
  \end{center}
\end{table}

Our first post-training runs failed in opposite ways, and reply length explains both.
Math-only GRPO at a 16K cap, with capped replies counted wrong, made replies 3--5$\times$ shorter (AIME from 54K to 12K tokens): problems that used to run out of budget now finish, which is where its MATH-500 and IFEval gains are, while on AIME the model stops too early and the problems that finish under both models lose $6.7$ points.
Multi-domain RL at a 32K cap, which gave capped replies no advantage, did the opposite: replies grew, and its MATH-500, IFEval and IFBench losses all sit in problems whose replies newly hit the budget, while the problems that finish both times hold or improve.
Split this way, nearly every significant thinking-mode change of five benchmarked RL checkpoints sits in problems that started or stopped fitting the budget, which a held-out check at one budget on hard math and code did not see.
This led to the length terms of \cref{eq:reward} and to the caps drawn from the benchmark budgets.
With them, reply length of \method{} + RL stays close to the distilled model's except on LiveCodeBench, where replies grew.

\end{document}